\documentclass[10pt,twocolumn,letterpaper]{article}

\usepackage[pagenumbers]{cvpr} %
\usepackage{iftex}
\ifXeTeX\usepackage[T1]{fontenc}\fi   %
\usepackage{graphicx}
\usepackage{amsmath,amssymb}
\usepackage{booktabs}
\usepackage{array}
\usepackage{xcolor}
\usepackage{colortbl}
\usepackage{listings}
\lstdefinestyle{supp}{
  language=Python, basicstyle=\ttfamily\scriptsize,
  commentstyle=\color{teal}, keywordstyle=\color{blue!50!black},
  stringstyle=\color{purple!60!black},
  numbers=left, numberstyle=\tiny\color{gray}, xleftmargin=1.6em,
  columns=fullflexible, keepspaces=true, breaklines=true,
  frame=single, rulecolor=\color{gray!40}, framesep=3pt,
  captionpos=b, aboveskip=0pt, belowskip=0pt, lineskip=-0.6pt}
\usepackage{placeins}   %
\definecolor{cvprblue}{rgb}{0.21,0.49,0.74}
\usepackage[pagebackref,breaklinks,colorlinks,allcolors=cvprblue]{hyperref}

\title{\vspace{-26pt}DraftFormer: Drawing-wide Attention\\for Panoptic Symbol Spotting in CAD Drawings}

\author{Sungwook Yoon\textsuperscript{1}\quad Jingdao Chen\textsuperscript{2}\quad Gunho Sohn\textsuperscript{3}\quad Jong Won Ma\textsuperscript{1,\,\dag}\\
\textsuperscript{1}Yonsei University\qquad \textsuperscript{2}Mississippi State University\qquad \textsuperscript{3}York University\\
{\footnotesize\tt numitoby@yonsei.ac.kr\quad chenjingdao@cse.msstate.edu\quad gsohn@yorku.ca\quad jongwon.ma@yonsei.ac.kr}\\[-2pt]
{\footnotesize \textsuperscript{\dag}Corresponding author}
}

\makeatletter
\g@addto@macro\@maketitle{%
  \begin{center}\vspace{-28pt}
  \includegraphics[width=\textwidth]{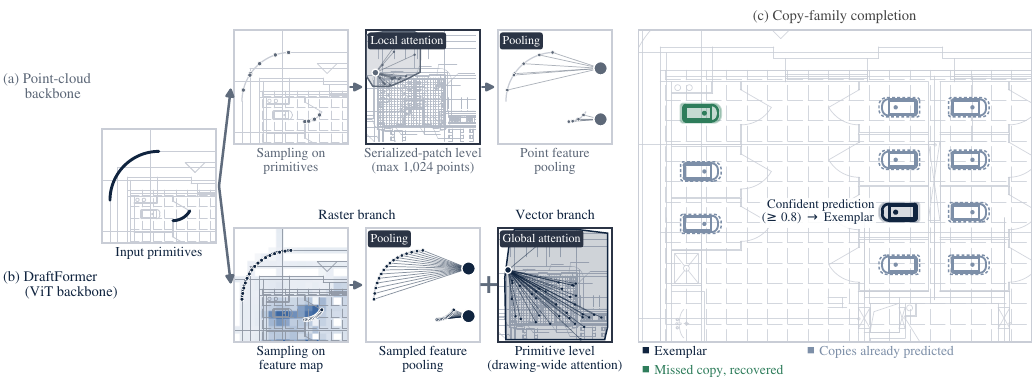}\par\vspace{2pt}
  \captionof{figure}{\textbf{Primitive-level processing in DraftFormer.} \textbf{(a)}~Point-cloud methods divide each primitive into multiple segments, apply local attention, and aggregate segment-level features into a single primitive representation. \textbf{(b)}~DraftFormer samples visual features at 16 reference points along each primitive from the rendered drawing's feature map and aggregates them through max pooling (raster branch), preserving the original primitive geometry while enabling drawing-wide attention (vector branch). \textbf{(c)}~Copy-family completion recovers instances missed during the initial prediction.}\label{fig:teaser}
  \end{center}\vspace{2pt}}
\makeatother
\begin{document}
\maketitle

\begin{abstract}
Panoptic symbol spotting aims to assign semantic and instance labels to
geometric primitives and identify symbol instances in computer-aided
design (CAD) drawings. Existing methods typically rely on point- or
line-based representations of CAD primitives, facing challenges in capturing the full spatial extent of each primitive while maintaining computational efficiency. We introduce DraftFormer, a raster--vector framework that
integrates visual features from a pretrained Vision Transformer (ViT)
with geometric representations of CAD primitives. Specifically, we
extract ViT features at multiple locations along each primitive and
aggregate them into a single primitive-level representation, capturing
visual information across each primitive without subdividing it into points or segments. In parallel, a vector
branch encodes primitive-level geometric attributes and models
inter-primitive relationships through drawing-wide self-attention. The
two branches are fused to jointly capture visual appearance, geometric
structure, and global contextual information. We further introduce
copy-family completion, a training-free post-processing strategy that
identifies geometrically identical symbol copies and propagates
high-confidence predictions to recover missed instances. On
FloorPlanCAD, DraftFormer achieves 89.1 panoptic quality (PQ) without
relying on layer, color, or text attributes, surpassing the previously reported best result without CAD-specific metadata by 0.7 points under the conventional evaluation protocol. The
model is trained for 50 epochs on a single GPU.
\end{abstract}

\section{Introduction}
\label{sec:intro}

Computer-aided design (CAD) drawings represent design information
through vector-based geometric primitives, such as lines, arcs, and
circles. Panoptic symbol spotting aims to assign semantic labels to
these primitives while grouping those belonging to countable objects
into distinct instances. This structured representation can support
downstream applications, including 3D reconstruction and automated
drawing interpretation~\cite{chen_heat_cvpr22,liu_r2v_iccv17,urbieta_plans2bim_jobe23,wang_cad2program_aaai25,xu_floorplan_survey_aic25,yue_roomformer_cvpr23}. The FloorPlanCAD
benchmark~\cite{fan_floorplancad_iccv21} formalized this task using real-world
architectural drawings annotated with 35 semantic classes and adopted a
primitive-level variant of the panoptic quality (PQ)
metric~\cite{kirillov_panoptic_cvpr19}.

Recent approaches have advanced panoptic symbol spotting through
various drawing representations and learning
architectures~\cite{fan_floorplancad_iccv21,cadtransformer_cvpr22,liu_sympoint_iclr24,wei_vecformer_neurips25,cadspotting_arxiv24,zheng_gatcadnet_cvpr22}. However, three limitations remain. First, several point- and line-based methods
convert CAD primitives into sampled points or segments for processing with point-cloud backbones~\cite{wei_vecformer_neurips25,cadspotting_arxiv24,liu_segcad_autcon27} (Table~\ref{tab:attn}). These representations can increase the number of input tokens and require additional aggregation to recover primitive-level features. Second, many existing approaches restrict
feature interactions to local neighborhoods, spatial windows, or
serialized patches~\cite{liu_sympoint_iclr24,wei_vecformer_neurips25,wu_ptv3_cvpr24,cadspotting_arxiv24,zheng_gatcadnet_cvpr22}. Although hierarchical
feature aggregation can expand the receptive field, directly capturing
drawing-level context remains challenging. Third, existing raster--vector approaches commonly extract
visual features from a representative location, such as the midpoint
of each primitive, potentially overlooking important visual information
distributed along each primitive~\cite{cadtransformer_cvpr22,luo_archcad_neurips25}.

To address these challenges, we introduce DraftFormer
(Fig.~\ref{fig:teaser}), a primitive-centric raster--vector framework
that decouples visual sampling density from geometric tokenization. Each CAD primitive remains a single geometric token, while pretrained Vision Transformer
(ViT)~\cite{simeoni_dinov3_arxiv25} features are sampled at multiple locations along its extent and pooled into a primitive-level visual representation. This design captures spatially distributed visual evidence without increasing the number of tokens. In parallel, a geometry-aware vector
branch models relationships among primitives through drawing-wide self-attention. The
resulting raster and vector features are fused and
passed to a query-based segmentation architecture~\cite{carion_detr_eccv20,cheng_mask2former_cvpr22} for
semantic and instance prediction.

Architectural CAD drawings frequently contain multiple copies
of the same symbol related by distance-preserving transformations. Despite
their geometric equivalence, these repeated instances may receive
inconsistent predictions due to differences in their surrounding
context. We therefore introduce copy-family completion, which identifies geometrically
identical symbol copies and propagates high-confidence predictions to
recover missed instances at inference time, without additional
annotations or model training.

We additionally identify three discrepancies between a widely adopted
PQ implementation~\cite{liu_sympoint_iclr24} and the published definition of the
metric, and report results under both the conventional protocol and a
definition-aligned protocol, which differ by 8.2 PQ points for DraftFormer.
Experiments on FloorPlanCAD demonstrate that DraftFormer achieves 89.1
PQ under the conventional protocol without using layer,
color, or text attributes, exceeding the previously reported without-prior
result of 88.4~\cite{wei_vecformer_neurips25}, and 80.9 PQ under the definition-aligned protocol.
DraftFormer is trained for 50 epochs in approximately 12 hours on a
single NVIDIA RTX 5090 GPU.

Our main contributions are summarized as follows:
\begin{enumerate}[leftmargin=*,itemsep=1pt,topsep=2pt]
\item We introduce DraftFormer, a primitive-centric raster--vector
framework that decouples visual sampling density from geometric tokenization, aggregating pretrained ViT features along each primitive through shape-aligned sampling while retaining a single geometric token for drawing-wide modeling.
\item We employ drawing-wide self-attention over primitive-level
geometric tokens in the vector branch to capture global contextual
relationships across the drawing.
\item We propose copy-family completion, a training-free geometric
correspondence procedure that propagates high-confidence predictions
across repeated symbols to recover missed instances without
additional annotations.
\item We identify discrepancies between the commonly used PQ
implementation and its published definition, provide implementations
of both evaluation protocols, and report results under both.
\end{enumerate}

\section{Related Work}
\label{sec:related}

\subsection{Panoptic Symbol Spotting in CAD Drawings}
\label{sec:related-pss}
FloorPlanCAD~\cite{fan_floorplancad_iccv21} established the benchmark for panoptic symbol spotting in CAD drawings, and subsequent studies have explored diverse input representations and learning architectures. Early approaches combined
convolutional neural networks (CNNs) for rasterized drawings with graph
convolutional networks for primitive-level prediction
refinement~\cite{fan_floorplancad_iccv21}. CADTransformer~\cite{cadtransformer_cvpr22} introduced a
Transformer-based architecture that represents geometric primitives as
tokens and incorporates raster-derived visual features. Graph attention
networks have also been employed to model interactions among
neighboring primitives using geometric information without raster
inputs~\cite{zheng_gatcadnet_cvpr22}. More recent approaches have investigated point-based
representations~\cite{liu_sympoint_iclr24,sympointv2_arxiv24,luo_archcad_neurips25}, dense geometric sampling along
primitives~\cite{liu_segcad_autcon27,cadspotting_arxiv24}, and line-based representations~\cite{wei_vecformer_neurips25}.

These approaches differ primarily in how they represent geometric
primitives and incorporate visual information. SymPoint~\cite{liu_sympoint_iclr24}
represents each primitive as a point with handcrafted geometric
features, whereas dense sampling approaches process multiple points
along individual primitives to capture more detailed geometric
information~\cite{liu_segcad_autcon27,cadspotting_arxiv24}. VecFormer~\cite{wei_vecformer_neurips25} instead approximates
primitives using line segments and employs a Point Transformer backbone
to extract line-level features, which are aggregated into
primitive-level representations after the backbone. These sampling-based
representations can increase the number of elements processed by the
backbone and require additional feature aggregation. Moreover, these
geometric feature extraction approaches do not directly leverage the
visual context available from rasterized drawings.

Raster-assisted methods provide complementary visual information by
extracting features from rendered CAD drawings.
CADTransformer~\cite{cadtransformer_cvpr22} and DPSS~\cite{luo_archcad_neurips25}, for example, use CNN-based visual encoders,
including HRNetV2-W48~\cite{wang_hrnet_tpami21}, and associate image features with individual
geometric primitives through single-location sampling. However,
sampling features at a representative location may overlook
visual information distributed along long primitives. Feature
sampling from multiple locations has also been explored in related
image and floor-plan understanding
tasks~\cite{gkioxari_meshrcnn_iccv19,jaderberg_stn_neurips15,kirillov_pointrend_cvpr20,liu_abcnet_cvpr20,wang_clipsampling_jcce25,xing_region,zhou_lcnn_iccv19}. 

Beyond geometric representations, existing approaches differ in their
use of CAD-specific metadata and additional input modalities. Some
methods incorporate layer or color information~\cite{sympointv2_arxiv24,luo_archcad_neurips25}, which
may be unavailable or inconsistently defined in
real-world drawings~\cite{luo_archcad_neurips25}. Other studies have investigated the use
of textual annotations~\cite{gong_textcad_arxiv26,liu_textenhanced_besc25}. 

\subsection{Query-Based Segmentation and Geometric Attention}
\label{sec:related-attn}
Query-based detection and segmentation frameworks employ learnable
object queries to predict instance-level masks, commonly using
bipartite matching to associate predictions with ground-truth instances
during training~\cite{carion_detr_eccv20,cheng_mask2former_cvpr22,kerssies_eomt_cvpr25}. 

Attention mechanisms have also been developed to incorporate spatial
and structural relationships between input elements. Relative
positional encodings and geometric attention biases represent pairwise
relationships within the attention computation, allowing the model to
account for spatial structure beyond individual token
features~\cite{liu_swin_iccv21,raffel_t5_jmlr20,shaw_relpos_naacl18,su_rope_neurocomputing24,ying_graphormer_neurips21}. In CAD drawing analysis,
CADTransformer~\cite{cadtransformer_cvpr22} incorporates relative geometric information
into neighborhood-aware attention, while graph-based
approaches~\cite{zheng_gatcadnet_cvpr22} explicitly model spatial relationships among
connected or neighboring primitives. Direction- and distance-dependent
attention biases have also been investigated in the decoder of a
point-based model~\cite{chen_polarsym_arxiv26}.

Although these mechanisms can capture local geometric context,
restricting attention to predefined neighborhoods may limit the
drawing-level context available to each primitive. 

\subsection{Geometric Repetition and Symbol Completion}
\label{sec:related-repeat}
Architectural CAD drawings frequently contain repeated geometric
patterns because identical symbols are reused throughout the design
process. Such repetitions provide structural information that can
complement learned semantic and instance predictions. Previous work has
exploited CAD-specific regularities and repeated symbols to facilitate
dataset annotation~\cite{luo_archcad_neurips25}, and repeated patterns have also been used for
exemplar-based counting in raster images~\cite{amininaieni_countgdpp_cvpr26}. More recently,
TempFit~\cite{xu_tempfit_arxiv26} formulated panoptic symbol spotting
as template retrieval and geometric alignment, using canonical symbol
templates to generate structurally consistent instances.

DraftFormer adopts a different strategy by exploiting geometric
repetition at inference time without requiring a template library or additional training. It identifies geometrically identical symbol copies within a
drawing and uses high-confidence predictions to recover missed symbol
instances.

\section{Method}
\label{sec:method}

\subsection{Problem Setting}
\label{sec:method-setting}
Given a CAD drawing represented by a set of
geometric primitives, including lines, arcs, and circles,
panoptic symbol spotting aims to assign semantic labels and instance
identities to individual primitives. FloorPlanCAD~\cite{fan_floorplancad_iccv21}, a vector-based dataset derived from real-world architectural projects, defines 35 semantic classes, comprising 30 thing classes that require instance-level differentiation and five stuff classes that require semantic classification only. We train and evaluate DraftFormer on its standard split of 6,965 training, 810 validation, and 3,827 test drawings.

\subsection{Overview}
\label{sec:method-overview}
\begin{figure*}[t]
\centering
\includegraphics[width=\textwidth]{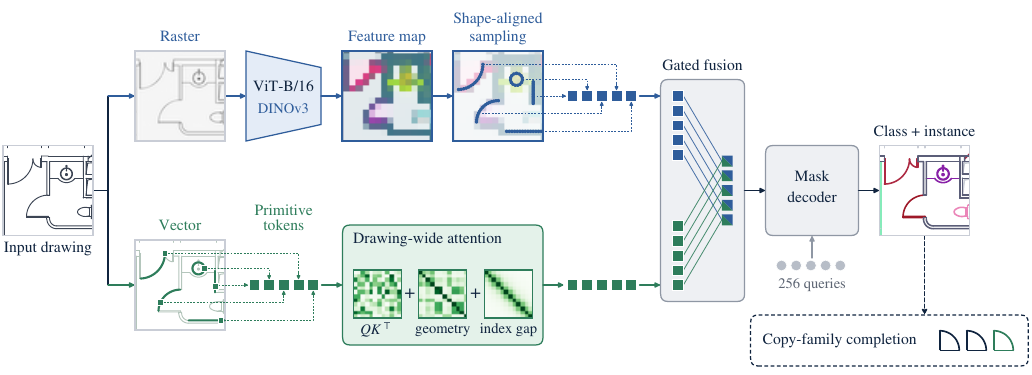}
\caption{\textbf{DraftFormer architecture.} The raster branch (blue) extracts visual feature maps from the input drawing using a pretrained ViT. The feature maps are visualized with distinct colors. Shape-aligned sampling is then applied to extract features at multiple locations along each CAD primitive while preserving its original geometry (Sec.~\ref{sec:method-raster}). The vector branch (green) encodes the type, length, orientation, and midpoint of each primitive and applies drawing-wide self-attention (Sec.~\ref{sec:method-graph}). A mask decoder with 256 queries predicts primitive-level labels. Copy-family completion (dashed) is applied as a post-processing step.}
\label{fig:arch}
\end{figure*}

As illustrated in Fig.~\ref{fig:arch}, DraftFormer processes a rasterized image and the vector geometry of each CAD drawing. The raster branch aggregates pretrained ViT~\cite{dosovitskiy_vit_iclr21,simeoni_dinov3_arxiv25} features into primitive-level representations through shape-aligned sampling (Sec.~\ref{sec:method-raster}). The vector branch encodes the type, length, orientation, and midpoint of each primitive and applies geometry-aware drawing-wide self-attention to model pairwise interactions (Sec.~\ref{sec:method-graph}). As in DPSS~\cite{luo_archcad_neurips25}, the two representations are integrated through gated feature fusion~\cite{huang_epnet_eccv20,luo_archcad_neurips25} and passed to a query-based mask decoder~\cite{cheng_mask2former_cvpr22}. After prediction, copy-family completion recovers symbol instances missed by the model (Sec.~\ref{sec:method-drafting}).

\subsection{Raster Branch: Shape-Aligned Visual Feature Sampling}
\label{sec:method-raster}
The raster branch extracts visual representations from rasterized CAD
drawings using a pretrained DINOv3 backbone~\cite{simeoni_dinov3_arxiv25}. CAD drawings
typically exhibit sparse visual content, and the semantic
interpretation of individual primitives often depends on their
geometric extent and surrounding context~\cite{fan_floorplancad_iccv21,cadtransformer_cvpr22}.

\begin{figure}[t]
\centering
\includegraphics[width=\columnwidth]{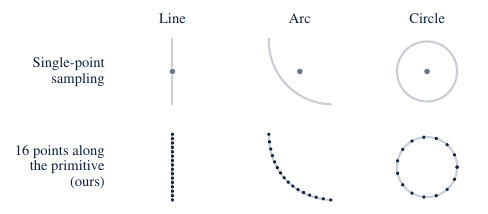}
\caption{\textbf{Shape-aligned sampling.} Top: CADTransformer and DPSS~\cite{cadtransformer_cvpr22,luo_archcad_neurips25} sample image features at a single location per primitive. Bottom: DraftFormer samples image features at 16 reference points distributed along each primitive.}
\label{fig:sampling}
\end{figure}

Previous raster-assisted methods associate image features with primitives through single-location sampling~\cite{cadtransformer_cvpr22,luo_archcad_neurips25}. We extract visual features at 16 reference
points distributed along each primitive's geometry
(Fig.~\ref{fig:sampling}). Unlike geometric point sampling used by
point-cloud backbones, these reference points are used exclusively to
retrieve features from the feature map. The original CAD
primitive is retained as a single geometric token throughout feature
extraction.

The ViT backbone processes the rasterized drawing independently of the
number of CAD primitives, while the subsequent feature sampling and
aggregation operations scale with the number of primitives. This design decouples visual sampling density from geometric tokenization
(Table~\ref{tab:attn}).

For line primitives, reference points are uniformly distributed
between their endpoints. For arcs, reference points are obtained from
a quadratic B\'ezier approximation derived from the arc endpoints and
midpoint. Circles are parameterized along their circumferences. 
Approximations of curved primitives may introduce positional
deviations.

The rasterized drawing is resized to $1024\times1024$ pixels and
processed by the ViT backbone to produce a $64\times64$ feature map.
Following ViTDet~\cite{li_vitdet_eccv22}, we build two additional scales from this
map, yielding three maps with strides of 4, 8, and 16 pixels. Visual features are sampled at each reference point across the three
scales~\cite{jaderberg_stn_neurips15}, after the point is shifted by a small learned offset
predicted from the geometry of the primitive~\cite{zhu_deformabledetr_iclr21}, and the sampled
features are aggregated through max pooling to obtain a primitive-level
visual representation.

To complement the shape-aligned features with information from the
surrounding region, we additionally incorporate region-based
features~\cite{xing_region}. Specifically, a square region with a side length
proportional to the primitive size is divided into a $7\times7$ grid,
following RoIAlign~\cite{he_maskrcnn_iccv17}. Features extracted from this region are
combined with the shape-aligned features to form the raster
representation of each primitive.

\begin{table}[tb]
  \centering
  \footnotesize
  \setlength{\tabcolsep}{3pt}
  \begin{tabular*}{\columnwidth}{@{\extracolsep{\fill}}l>{\raggedright\arraybackslash}p{1.05in}>{\raggedright\arraybackslash}p{1.0in}@{}}
    \toprule
    Method & Primitive representation & Attention scope (as stated) \\
    \midrule
    GAT-CADNet~\cite{zheng_gatcadnet_cvpr22} & one vertex per primitive & 30 neighbors \\
    SymPoint~\cite{liu_sympoint_iclr24} & one point per primitive & spherical region \\
    SymPointV2~\cite{sympointv2_arxiv24} & one point per primitive & not stated \\
    DPSS~\cite{luo_archcad_neurips25} & one point per primitive & not stated \\
    CADSpotting~\cite{cadspotting_arxiv24} & dense points per primitive & serialized patches \\
    SegCAD~\cite{liu_segcad_autcon27} & dense points per primitive & serialized patches \\
    VecFormer~\cite{wei_vecformer_neurips25} & line segments per primitive & serialized patches \\
    \midrule
    \textbf{DraftFormer} & \textbf{one token per primitive (16 reference points)} & \textbf{all primitives in the drawing} \\
    \bottomrule
  \end{tabular*}
  \caption{\textbf{Primitive representation and attention scope.}}
  \label{tab:attn}
\end{table}

\subsection{Vector Branch: Primitive Geometry and Drawing-Wide Attention}
\label{sec:method-graph}
While the raster branch captures visual information, the vector branch represents each primitive as a single geometric token encoding its type, length, orientation, and midpoint. As illustrated in Fig.~\ref{fig:arch}, the geometry-aware attention~\cite{vaswani_transformer_neurips17,ying_graphormer_neurips21} combines query--key similarity with two additional terms: a geometric relation bias and an entity-index-gap bias. These terms incorporate pairwise geometric relationships and the gap between entity indices, the positions of primitives in the drawing file, into the attention scores. Unlike neighborhood-based or serialized-patch attention (Table~\ref{tab:attn}), they do not restrict the attention scope: each primitive can directly attend to all other primitives in the drawing, enabling information exchange across spatially distant structures.

With memory-efficient exact attention~\cite{dao_flashattention2_iclr24,dao_flashattention_neurips22,rabe_attention_memory_arxiv21}, gradient accumulation, bfloat16 mixed precision, and gradient checkpointing~\cite{chen_checkpoint_arxiv16}, DraftFormer processes the largest training drawing in FloorPlanCAD (32{,}416 primitives) on a single GPU with 32\,GB of memory (Sec.~F of the supplementary material).

\paragraph{Feature fusion and mask prediction.}
The resulting vector representations are integrated with raster features through gated fusion~\cite{huang_epnet_eccv20,luo_archcad_neurips25}. A query-based mask decoder~\cite{cheng_maskformer_neurips21,cheng_mask2former_cvpr22} with 256 learnable queries then predicts primitive-level semantic classes and instance masks from the fused representations. During training, Hungarian matching~\cite{carion_detr_eccv20} associates predicted queries with ground-truth instances, and an additional prediction head estimates the intersection-over-union (IoU) of each predicted mask~\cite{wei_vecformer_neurips25}. During inference, predictions are ranked according to their class probabilities and estimated mask quality, and low-confidence predictions are discarded.

\subsection{Copy-Family Completion}
\label{sec:method-drafting}
Architectural CAD drawings frequently contain repeated symbols
resulting from the reuse of standardized geometric
components~\cite{luo_archcad_neurips25}. We refer to a symbol instance and its
geometrically identical copies within the same drawing as a
\emph{copy family}.

\begin{figure}[t]
\centering
\includegraphics[width=0.80\columnwidth]{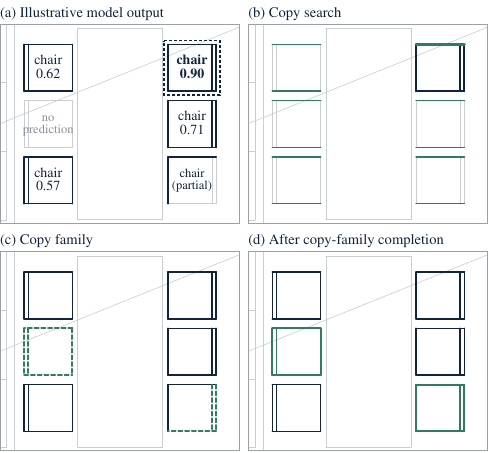}
\caption{\textbf{Copy-family completion.} \textbf{(a)}~Five chairs are predicted, including one high-confidence prediction ($\geq 0.8$) and one partial prediction. \textbf{(b)}~Candidate primitives (green) are matched to an exemplar primitive (bold line). \textbf{(c)}~Four of six family members are completely labeled as chairs. \textbf{(d)}~The missed chair is recovered, and the partial prediction is completed (green).}
\label{fig:cfc}
\end{figure}

Although these copies generally share the same semantic class, their
predicted labels and instance masks may differ because of variations in
surrounding context. Copy-family completion exploits geometric
correspondence among repeated symbols to recover missed instances and complete partially predicted instances, without
additional training or annotations (Fig.~\ref{fig:cfc}).

Each predicted thing instance with a confidence score of at least $\tau=0.8$ serves as an exemplar. For each exemplar, copy-family completion searches the
drawing for geometrically identical copies.

Specifically, an exemplar primitive is selected and
matched to candidate primitives of the same type and length. Each
candidate placement is then verified by applying a distance-preserving
transformation, including translation, rotation, or reflection, and
checking whether all transformed exemplar primitives coincide with
primitives in the drawing within a predefined geometric tolerance.

The exemplar and its $K$ verified copies form a copy family. Let $F$ be
the number of these copies that are already predicted as the exemplar's class, with a weighted IoU above 0.5, the matching criterion
of PQ. The family is accepted when the recognized members, the
exemplar and the $F$ copies, form at least half of the family:
\begin{equation}
\frac{1+F}{1+K}\;\ge\;\phi,\qquad \phi=0.5.
\label{eq:cfc}
\end{equation}
For an accepted family, copy-family completion assigns a new instance prediction to an
unrecognized copy using the exemplar's semantic class. If a copy
already has a partial prediction of the same class, its predicted mask
is expanded to include the complete set of geometrically matched
primitives.
To reduce conflicts with existing predictions, copy-family completion does not overwrite
predictions assigned to different semantic classes, and each candidate
copy is modified at most once.

\begin{table*}[t]
  \centering
  \small
  \setlength{\tabcolsep}{4pt}
  \renewcommand{\arraystretch}{1.0}
  \begin{tabular*}{\textwidth}{@{\extracolsep{\fill}}llllrrrrr@{}}
    \toprule
    & & & & & \multicolumn{3}{c}{w/o prior} & \multicolumn{1}{c@{}}{w/ prior} \\
    \cmidrule(lr){6-8}\cmidrule(l){9-9}
    Method & Backbone & Prior & GPUs & \multicolumn{1}{c}{Epochs} & \multicolumn{1}{c}{PQ} & \multicolumn{1}{c}{SQ} & \multicolumn{1}{c}{RQ} & \multicolumn{1}{c@{}}{PQ} \\
    \midrule
    GAT-CADNet~\cite{zheng_gatcadnet_cvpr22} & GAT & none  & --                & 100         & 73.7 & 91.4 & 80.7 & --   \\
    SymPoint~\cite{liu_sympoint_iclr24}      & PTv1 & none  & 8$\times$A100      & 1{,}000     & 83.3 & 91.4 & 91.1 & --   \\
    SymPointV2~\cite{sympointv2_arxiv24}     & PTv1 & layer & 8$\times$A100      & 250         & 84.6 & 92.2 & 91.7 & 90.1 \\
    PolarSym~\cite{chen_polarsym_arxiv26}   & PTv1 & layer & 2$\times$V100      & 50          & --   & --   & --   & 87.2 \\
    DPSS~\cite{luo_archcad_neurips25}        & PTv2+HRNetV2-W48 & layer & 8$\times$A800      & 50          & 86.2 & 93.0 & 92.6 & 89.5 \\
    TempFit~\cite{xu_tempfit_arxiv26}        & PTv3 & none  & 8$\times$RTX 4090  & 500         & 86.2 & --   & --   & --   \\
    CADSpotting~\cite{cadspotting_arxiv24}   & PTv3 & color & 8$\times$A100      & 512         & 87.4 & 93.5 & 93.4 & 88.9 \\
    SegCAD~\cite{liu_segcad_autcon27} & PTv3 & none & 8$\times$A40   & 200         & 87.7 & \textbf{95.4} & 92.0 & -- \\
    VecFormer~\cite{wei_vecformer_neurips25} & PTv3 & layer & 8$\times$A100-80GB & 500         & 88.4 & --   & --   & \textbf{91.1} \\
    \midrule
    DraftFormer w/o copy-family completion & ViT-B/16 (DINOv3) & none & 1$\times$RTX 5090 & 50 & 88.8 & 95.1 & 93.4 & -- \\
    \textbf{DraftFormer (Ours)} & ViT-B/16 (DINOv3) & none & \textbf{1$\times$RTX 5090} & \textbf{50} & \textbf{89.1} & 95.0 & \textbf{93.7} & -- \\
    \bottomrule
  \end{tabular*}
  \caption{\textbf{Performance comparison and training configurations on FloorPlanCAD.} GAT and PT denote Graph Attention and Point Transformer~\cite{zhao_pointtransformer_iccv21,wu_ptv2_neurips22,wu_ptv3_cvpr24} backbones, respectively. DraftFormer results are averaged over three random seeds.}
  \label{tab:sota}
\end{table*}

\section{Experiments}
\label{sec:experiments}

\subsection{Dataset and Experimental Settings}
\label{sec:exp-setup}
We use the complete official training, validation, and test splits of FloorPlanCAD~\cite{fan_floorplancad_iccv21} (Sec.~\ref{sec:method-setting}) without excluding drawings or primitives.

Following the without-prior setting adopted in previous
studies~\cite{luo_archcad_neurips25,wei_vecformer_neurips25}, DraftFormer does not use CAD-specific metadata,
including layer identifiers, colors, or textual annotations. Instead,
the model uses primitive geometry, entity indices, and grayscale
rasterizations of the drawings as input. This setting avoids dependence on
additional drawing attributes that may be unavailable or inconsistently
defined across CAD files. 

\paragraph{Implementation details.}
DraftFormer is trained for 50 epochs with a batch size of four on a
single NVIDIA RTX 5090 GPU with 32\,GB of memory. We employ AdamW~\cite{loshchilov_adamw_iclr19} with an
initial learning rate of $1\times10^{-4}$, a weight decay of 0.01,
and a cosine decay schedule~\cite{loshchilov_sgdr_iclr17} after a three-epoch linear
warmup. The pretrained DINOv3 ViT-B/16 backbone is
fine-tuned end-to-end using a learning rate multiplier of 0.3.
Data augmentation is applied to 50\% of the training samples and
includes random scaling (0.5--1.5$\times$), translation (up to 30\%),
horizontal and vertical flips, and primitive dropping (10\%).
The segmentation objective follows Mask2\-Former~\cite{cheng_mask2former_cvpr22}, with
additional primitive-level classification and mask-quality prediction
losses. The checkpoint and the copy-family completion thresholds are
selected on the validation split. DraftFormer is trained three times
independently, and we report the mean of the three runs. Ablation
variants are trained once, and analyses of individual predictions use
the run with the highest validation PQ.

\subsection{Evaluation Metrics and Protocols}
\label{sec:exp-metric}
Panoptic symbol spotting is evaluated using panoptic quality (PQ),
which combines segmentation quality (SQ) and recognition quality
(RQ)~\cite{kirillov_panoptic_cvpr19}. Following FloorPlanCAD~\cite{fan_floorplancad_iccv21}, we compute IoU over sets of geometric primitives rather
than image pixels, weighting each primitive $e$ by $\log\bigl(1{+}L(e)\bigr)$,
where $L(e)$ denotes its geometric length.

Under the published metric definition, a predicted instance and a
ground-truth instance can be matched when they share the same semantic
class and their IoU exceeds 0.5, subject to one-to-one matching.
Matched predictions are counted as true positives (TP), while unmatched
predictions and ground-truth instances are counted as false positives
(FP) and false negatives (FN), respectively.

The evaluation metrics are computed as
\begin{gather}
\mathrm{SQ}=\frac{1}{|\mathit{TP}|}\!\sum_{\mathit{TP}}\mathrm{IoU},\qquad
\mathrm{RQ}=\frac{|\mathit{TP}|}
{|\mathit{TP}|+\tfrac12|\mathit{FP}|+\tfrac12|\mathit{FN}|},\notag\\[2pt]
\mathrm{PQ}=\mathrm{SQ}\times\mathrm{RQ}.
\label{eq:pq}
\end{gather}

\paragraph{Analysis of evaluation protocol discrepancies.}
The original panoptic quality metric was introduced with reference
implementations for image segmentation~\cite{kirillov_panopticfpn_cvpr19,kirillov_panoptic_cvpr19,xiong_upsnet_cvpr19}, yet
metric definitions and their implementations can differ and lead to
inconsistent evaluation results~\cite{padilla_detmetrics_electronics21}.
We identify three discrepancies between the published FloorPlanCAD
metric definition and the publicly available evaluation implementation
associated with SymPoint~\cite{liu_sympoint_iclr24}, which has subsequently been
adopted or adapted by several methods~\cite{sympointv2_arxiv24,luo_archcad_neurips25,wei_vecformer_neurips25,cadspotting_arxiv24}.
First, unmatched predictions are not consistently counted as false
positives. Second, an incorrect-class prediction that overlaps a
ground-truth instance with IoU greater than 0.5 may prevent that
instance from being counted as a false negative. Third, one-to-one
matching is not enforced, and several predictions can match the same
ground-truth instance. These differences can inflate the reported PQ.
For the run with the highest validation PQ, duplicating each prediction
once increases the conventional PQ by 2.3 points without any additional
correct detection, whereas the definition-aligned PQ does not change.

We therefore report results under two protocols. The conventional
protocol reproduces the widely adopted implementation, while the definition-aligned protocol enforces one-to-one matching and explicit false-positive and false-negative accounting. To handle overlapping predictions, the latter additionally retains only the most confident prediction among same-class predictions with mutual IoU above 0.5 before matching predictions to ground truth in confidence order. This overlap suppression is an implementation choice beyond the published metric definition. It changes no count
for DraftFormer and raises the PQ of methods whose predictions overlap
(Sec.~E of the supplementary material). For DraftFormer, identical
predictions yield 89.1 PQ under the conventional protocol and 80.9
under the definition-aligned protocol, and much of this 8.2-point
difference is due to counting previously ignored unmatched predictions
as false positives. Table~\ref{tab:samebudget} reports results under
the two protocols, including the baselines re-scored in Sec.~\ref{sec:exp-main}. The retrained VecFormer exhibits a larger difference because its
overlapping predictions are handled differently by the two protocols.
We provide both evaluation implementations, and comparisons with
previously reported FloorPlanCAD results use the conventional protocol
unless otherwise stated.

\subsection{Main Results}
\label{sec:exp-main}
Table~\ref{tab:sota} summarizes the performance of DraftFormer and
previously reported methods on FloorPlanCAD. Under the without-prior
setting, DraftFormer achieves a PQ of 89.1 on the
official test split, averaged over three independent training runs
(standard deviation 0.1), surpassing the previously reported best score of
88.4 by 0.7 points. This performance is obtained after 50
training epochs on a single GPU, with fewer GPUs and training epochs
than the PTv3-based methods in Table~\ref{tab:sota}.
The SQ and RQ are 95.0 and 93.7, and the PQ is 90.2 for thing classes and 76.8 for stuff classes.

\begin{table}[tb]
  \centering
  \footnotesize
  \setlength{\tabcolsep}{2.5pt}
  \begin{tabular*}{\columnwidth}{@{\extracolsep{\fill}}lrrrrrr@{}}
    \toprule
    & \multicolumn{3}{c}{conventional} & \multicolumn{3}{c@{}}{definition-aligned} \\
    \cmidrule(lr){2-4}\cmidrule(l){5-7}
    Method & PQ & SQ & RQ & PQ & SQ & RQ \\
    \midrule
    VecFormer~\cite{wei_vecformer_neurips25}$^{\dagger}$ & 85.9 & 90.2 & \textbf{95.2} & 32.1 & 92.0 & 34.9 \\
    SymPoint~\cite{liu_sympoint_iclr24}$^{\dagger}$ & 47.5 & 83.6 & 56.9 & 40.4 & 83.6 & 48.4 \\
    SymPoint~\cite{liu_sympoint_iclr24}$^{\ddagger}$ & 76.7 & 87.2 & 87.9 & 61.8 & 87.2 & 70.9 \\
    \midrule
    \textbf{DraftFormer} & \textbf{89.1} & \textbf{95.0} & 93.7 & \textbf{80.9} & \textbf{95.0} & \textbf{85.1} \\
    \bottomrule
  \end{tabular*}
  \caption{\textbf{Re-scoring under both protocols} (Sec.~\ref{sec:exp-metric}). $^{\dagger}$Public code run in our setting with one GPU for 50 epochs (VecFormer has no released trained weights). $^{\ddagger}$Authors' released 50-epoch checkpoint. DraftFormer results are averaged over three random seeds (PQ standard deviations: 0.1 and 0.2 under the two protocols, respectively).}
  \label{tab:samebudget}
\end{table}

Re-scoring under the definition-aligned protocol requires the predictions
of a model, and the weights for the published results of VecFormer and
SymPoint have not been released. We therefore train both methods with their
public code under our training budget, a single NVIDIA RTX 5090 GPU for 50
epochs, and also evaluate
the 50-epoch checkpoint released for SymPoint. 
Under this budget, DraftFormer attains 89.1 and 80.9 PQ under the
conventional and definition-aligned protocols (Table~\ref{tab:samebudget}). Because the baselines are not trained with their original schedules, these results show the effect of the protocols rather than a ranking of fully trained methods. We also evaluate DraftFormer on the public 40K subset of ArchCAD-400K~\cite{luo_archcad_neurips25}, achieving 89.8 PQ under the conventional
protocol and 83.2 PQ under the definition-aligned protocol (Sec.~C of
the supplementary material).

Figure~\ref{fig:qualitative} presents qualitative predictions on
FloorPlanCAD test drawings for the four classes on which DraftFormer
improves most over the best per-class PQ reported by SymPoint,
SymPointV2, and CADSpotting. VecFormer does not report per-class PQ.
The four classes comprise three line-dominant classes
(curtain wall, parking spot, and folding door) and one that contains
arcs (bath). In the examples shown, the predictions of DraftFormer
agree with the ground truth.

\begin{figure}[t]
\centering
\includegraphics[width=\columnwidth]{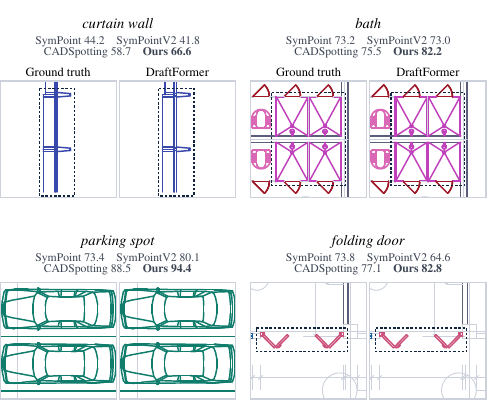}
\caption{\textbf{Qualitative results on the FloorPlanCAD test split} for the four classes with the largest gain over the best per-class PQ reported by SymPoint~\cite{liu_sympoint_iclr24}, SymPointV2~\cite{sympointv2_arxiv24}, and CADSpotting~\cite{cadspotting_arxiv24}. Dashed boxes indicate the instances of the named class.}
\label{fig:qualitative}
\end{figure}

\subsection{Ablation Study}
\label{sec:exp-ablation}
\begin{table}[tb]
\centering
\footnotesize
\setlength{\tabcolsep}{2pt}
\begin{tabular*}{\columnwidth}{@{}l@{\extracolsep{\fill}}r@{\extracolsep{0pt}\hspace{5pt}}r@{\hspace{11pt}}r@{\hspace{5pt}}r@{}}
\toprule
& \multicolumn{2}{c}{conv.} & \multicolumn{2}{c@{}}{def.} \\
\cmidrule(r{5pt}){2-3}\cmidrule{4-5}
Method & PQ & $\Delta$ & PQ & $\Delta$ \\
\midrule
DraftFormer (Ours) & 89.1 & & 80.9 & \\
\midrule
\multicolumn{5}{@{}l}{\emph{1. Raster branch and shape-aligned sampling (Sec.~\ref{sec:method-raster})}} \\
w/o raster branch & 61.7 & $-27.4$ & 50.0 & $-30.9$ \\
w/o pretraining & 82.5 & $-6.6$ & 72.1 & $-8.8$ \\
One central reference point & 88.4 & $-0.7$ & 79.7 & $-1.2$ \\
One point, one scale, no region features & 88.2 & $-0.9$ & 79.8 & $-1.1$ \\
\midrule
\multicolumn{5}{@{}l}{\emph{2. Vector branch and drawing-wide attention (Sec.~\ref{sec:method-graph})}} \\
w/o vector branch & 85.7 & $-3.4$ & 77.6 & $-3.3$ \\
Local attention (nearest neighbors) & 88.4 & $-0.7$ & 80.3 & $-0.6$ \\
Local attention (serialized patches) & 88.7 & $-0.4$ & 80.5 & $-0.4$ \\
\midrule
\multicolumn{5}{@{}l}{\emph{3. Copy-family completion (Sec.~\ref{sec:method-drafting})}} \\
w/o copy-family completion & 88.8 & $-0.3$ & 80.6 & $-0.3$ \\
\bottomrule
\end{tabular*}
\caption{\textbf{Ablation study.} conv.\ and def.\ denote PQ under the conventional and definition-aligned protocols. $\Delta$ is relative to the full model (mean of three training runs).}
  \label{tab:ablation}
\end{table}

\begin{table}[tb]
\centering
\footnotesize
\setlength{\tabcolsep}{4pt}
\begin{tabular*}{\columnwidth}{@{\extracolsep{\fill}}llrr@{}}
\toprule
& & \multicolumn{2}{c@{}}{PQ} \\
\cmidrule(l){3-4}
Backbone & Pretraining & \multicolumn{1}{c}{conv.} & \multicolumn{1}{c@{}}{def.} \\
\midrule
ViT-B/16 & DINOv3 & \textbf{89.1} & \textbf{80.9} \\
ViT-B/16 & DeiT (ImageNet-1k) & 87.5 & 78.7 \\
ViT-B/16 & none & 82.5 & 72.1 \\
HRNetV2-W48 (CNN) & ImageNet-1k & 88.6 & 79.7 \\
\bottomrule
\end{tabular*}
\caption{\textbf{Image backbone.} PQ under the conventional (conv.) and definition-aligned (def.) protocols. DINOv3 is self-supervised on 1.7B images, and DeiT~\cite{touvron_deit_icml21} and HRNetV2-W48 are supervised on ImageNet-1k. HRNetV2-W48 is the CNN encoder of DPSS.}
\label{tab:backbone}
\end{table}

Each architectural variant is retrained using the same single-GPU,
50-epoch training schedule and evaluated using both protocols
(Table~\ref{tab:ablation}).

\paragraph{Raster branch.}
Pretrained visual features are the largest contributor to performance:
removing the raster branch reduces PQ by 27.4 points, and removing
pretraining by 6.6 points (Tables~\ref{tab:ablation}
and~\ref{tab:backbone}). With an HRNetV2-W48 encoder~\cite{wang_hrnet_tpami21} pretrained on
ImageNet-1k~\cite{russakovsky_imagenet_ijcv15}, the proposed framework achieves 88.6 PQ, compared with
86.2 reported by DPSS~\cite{luo_archcad_neurips25}. Replacing the 16
shape-aligned reference points with a single reference point at the
primitive center, while retaining the
other raster components, reduces PQ by 0.7 points. Reducing the sampling
further to one scale without region features, the setting closest to
CADTransformer and DPSS~\cite{cadtransformer_cvpr22,luo_archcad_neurips25}, lowers PQ by 0.9 points. On the validation
split, the gain from shape-aligned sampling is largest for primitives
whose reference points span nine or more image patches, where
per-primitive accuracy improves by 1.2 points. The gain saturates as the number of reference points increases: 4, 8, and 16
reference points achieve 88.9, 89.1, and 89.1 PQ.

\paragraph{Vector branch.}
The two branches are complementary: the vector branch alone achieves
61.7 PQ and the raster branch alone 85.7 PQ, compared with 89.1 for the
complete model. Restricting attention to the 16 nearest spatial
neighbors reduces PQ by 0.7 points, and restricting it to serialized
patches of 128 primitives by 0.4 points. On the validation split and
before copy-family completion, most of this difference arises in stuff
classes. With 16 nearest neighbors, stuff PQ decreases by 3.2 points,
whereas thing PQ decreases by 0.6 points, and the
per-primitive accuracy on walls decreases by 1.8 points. Accuracy decreases mainly on lines (1.6 points) rather than arcs (0.1 points).

\paragraph{Copy-family completion.}
Copy-family completion recovers symbols that the model misses: adding
it to the trained model improves PQ by 0.3 points under both protocols. On the test split, it
adds 461 symbol instances and expands 50 partially predicted
instances. Because the conventional protocol does not consistently count unmatched
predictions as false positives, we assess the changes under the
definition-aligned protocol, where they add 396 true positives and 63
false positives. The
same settings also improve PQ by 0.2 points on ArchCAD-400K and
increase the definition-aligned PQ of a retrained VecFormer baseline by
0.3 points.

\section{Conclusion}
\label{sec:conclusion}
We presented DraftFormer, a primitive-centric raster--vector framework
for panoptic symbol spotting in CAD drawings. It aggregates pretrained
ViT features along each primitive, models drawing-wide context among
primitives, and recovers missed symbol instances through training-free
copy-family completion. On FloorPlanCAD, DraftFormer achieves 89.1 PQ
under the conventional protocol, surpassing the previous best without-prior result of 88.4, and 80.9 PQ under the definition-aligned protocol, with
a single GPU for training. We also provide implementations of both
evaluation protocols to support reproducible comparisons.

\paragraph{Limitations and future work.}
Copy-family completion is limited to geometrically identical symbols
related by distance-preserving transformations and does not recover
instances that differ in scale or geometric structure. Moreover, it
cannot correct systematic misclassifications shared by most members of
a copy family. DraftFormer also attains lower PQ on stuff classes than on thing classes, indicating remaining challenges in
representing spatially extended structures such as walls and railings.
Future work will investigate more flexible geometric matching
strategies and richer representations for extended primitives to
improve robustness across diverse CAD drawings.

\FloatBarrier

\clearpage
\makeatletter\gdef\thetitle{DraftFormer: Drawing-wide Attention\\for Panoptic Symbol Spotting in CAD Drawings}\makeatother
\maketitlesupplementary
\widowpenalty=10000 \clubpenalty=10000
\setcounter{section}{0}
\renewcommand{\thesection}{\Alph{section}}
\renewcommand{\theHsection}{supp.\Alph{section}}
This supplementary material provides additional experimental results and implementation details, including the FloorPlanCAD classes
(Sec.~\ref{sec:supp-classes}), per-class results
(Sec.~\ref{sec:supp-perclass}), evaluation on ArchCAD-400K
(Sec.~\ref{sec:supp-archcad}), additional qualitative results (Sec.~\ref{sec:supp-qualitative}), evaluation protocol details (Sec.~\ref{sec:supp-scorer}), memory footprint and training time
(Sec.~\ref{sec:supp-training}), computational efficiency
(Sec.~\ref{sec:supp-efficiency}), copy-family completion details (Sec.~\ref{sec:supp-cfc}), and further analyses of drawing-wide attention and shape-aligned sampling (Sec.~\ref{sec:supp-attn}). All experimental settings follow the main paper. While the main paper reports results averaged over three training runs, the analyses in this supplement use the run achieving the highest validation PQ. This run achieves test PQ scores of 89.2 and 81.1 under the conventional and definition-aligned protocols, respectively.

\section{The 35 Classes of FloorPlanCAD}
\label{sec:supp-classes}
\begin{figure*}[t]
\centering
\includegraphics[width=\textwidth]{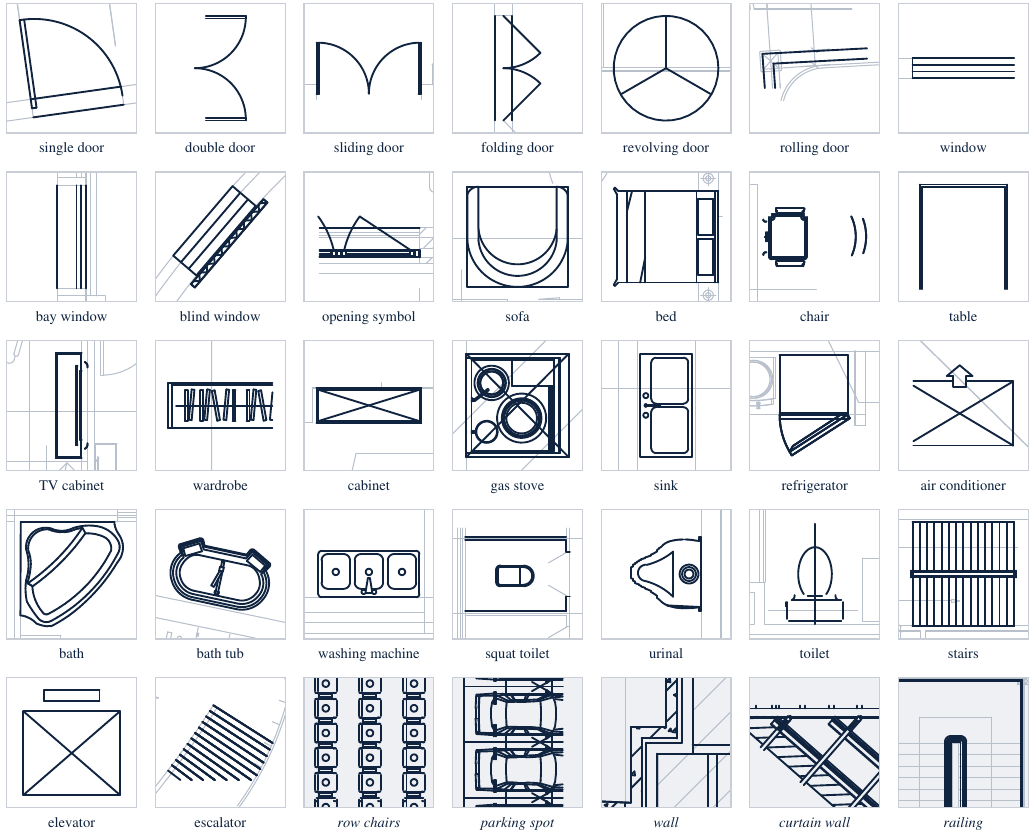}
\caption{\textbf{Representative examples of the 35 FloorPlanCAD classes.} The target class is highlighted in dark blue, while the remaining primitives are shown in light gray. Shaded cells with italic labels indicate the five stuff classes.}
\label{fig:supp-symbols}
\end{figure*}

\begin{figure*}[t]
\centering
\includegraphics[width=\textwidth]{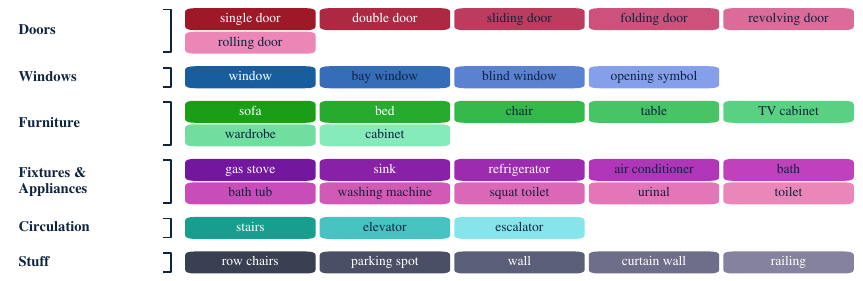}
\caption{\textbf{Class colors} used in the qualitative FloorPlanCAD figures.}
\label{fig:supp-colormap}
\end{figure*}

Figure~\ref{fig:supp-symbols} illustrates a representative example of each of the 35 FloorPlanCAD classes, while Fig.~\ref{fig:supp-colormap} provides the color legend used in the qualitative figures.

\begin{figure*}[t]
\centering
\includegraphics[width=\textwidth]{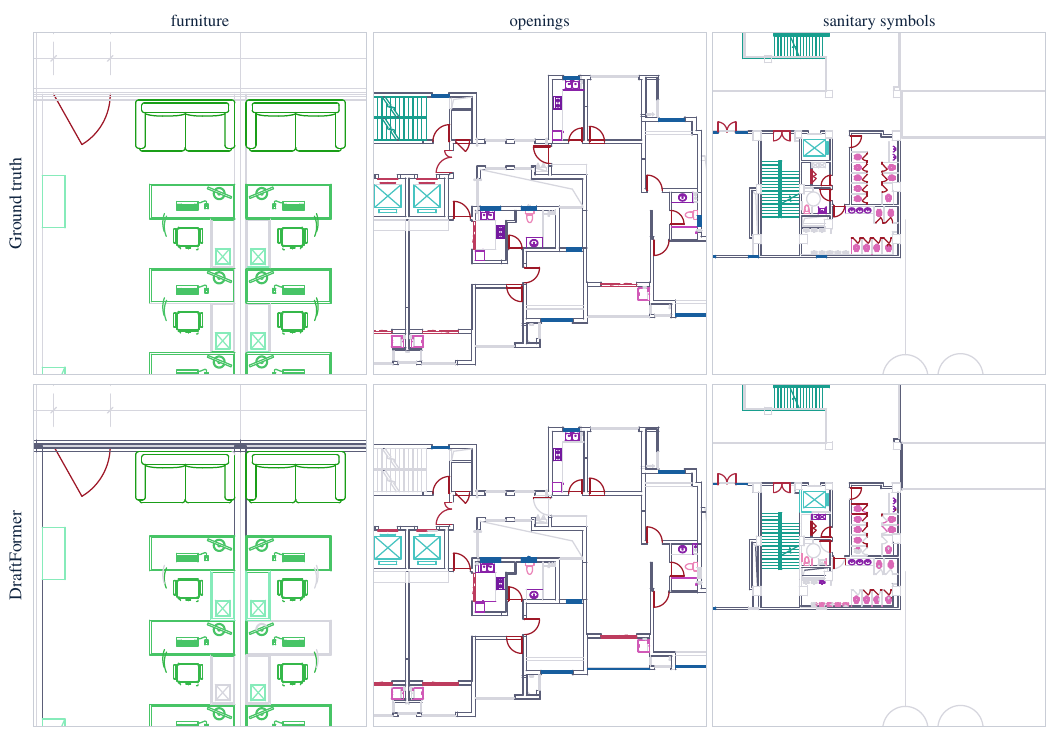}
\caption{\textbf{Additional qualitative results on FloorPlanCAD (1/2).} Top: ground truth. Bottom: DraftFormer. Colors follow Fig.~\ref{fig:supp-colormap}. Gray marks unlabeled or unpredicted primitives.}
\label{fig:supp-gallery1}
\end{figure*}

\begin{figure*}[t]
\centering
\includegraphics[width=\textwidth]{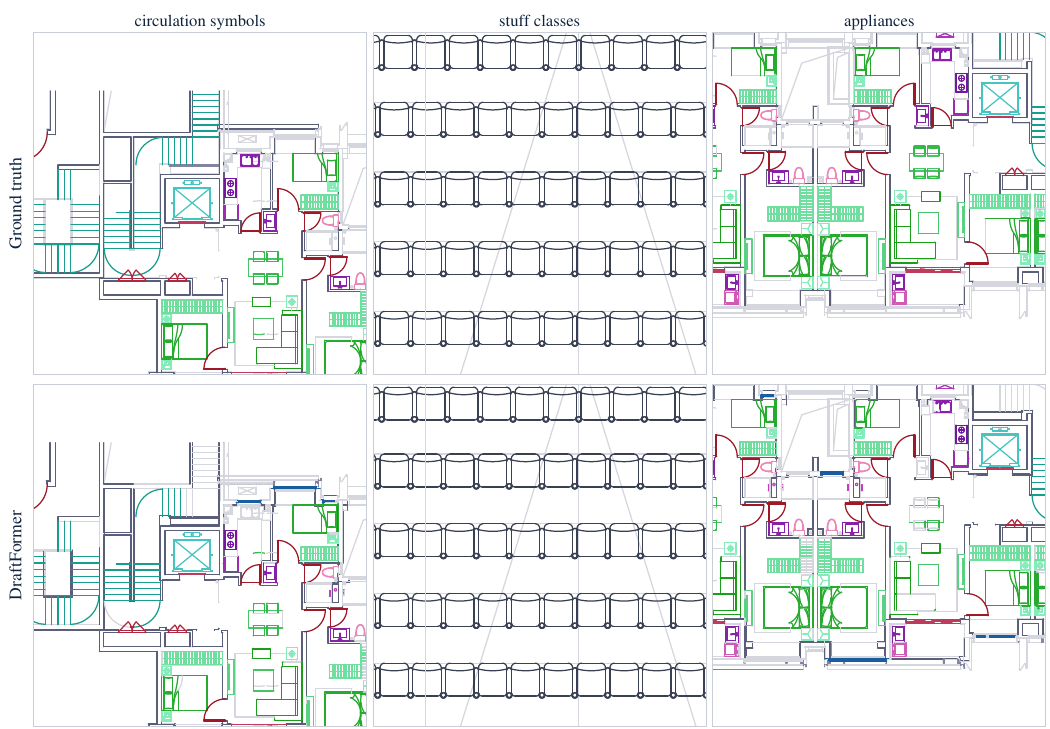}
\caption{\textbf{Additional qualitative results on FloorPlanCAD (2/2).} Rows and colors as in Fig.~\ref{fig:supp-gallery1}.}
\label{fig:supp-gallery2}
\end{figure*}

\begin{figure*}[t]
\centering
\includegraphics[width=\textwidth]{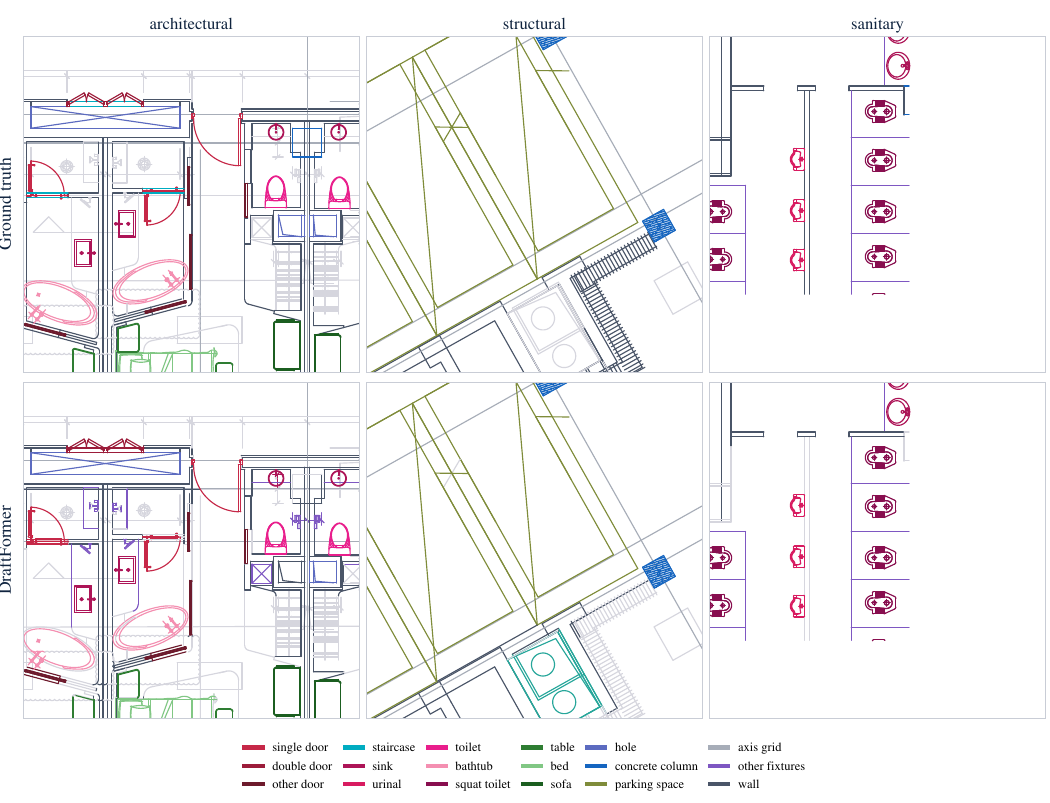}
\caption{\textbf{Qualitative results on ArchCAD-400K.} Top: ground truth. Bottom: DraftFormer. Gray marks unlabeled or unpredicted primitives.}
\label{fig:supp-archcad}
\end{figure*}

\section{Per-Class Results}
\label{sec:supp-perclass}
Table~\ref{tab:perclass} provides a class-wise breakdown of DraftFormer's performance on the FloorPlanCAD test split under the conventional evaluation protocol.

\begin{table}[tb]
\centering
\footnotesize
\setlength{\tabcolsep}{5pt}
\renewcommand{\arraystretch}{0.93}
\begin{tabular}{@{}lrrrr@{}}
\toprule
Class & Instances & PQ & SQ & RQ \\
\midrule
single door & 9,897 & 93.9 & 96.7 & 97.1 \\
double door & 5,757 & 94.3 & 96.6 & 97.6 \\
sliding door & 2,448 & 97.1 & 98.7 & 98.4 \\
folding door & 58 & 82.8 & 89.0 & 93.0 \\
revolving door & 1 & 0.0 & 0.0 & 0.0 \\
rolling door & 1 & 0.0 & 0.0 & 0.0 \\
window & 8,657 & 89.3 & 96.5 & 92.6 \\
bay window & 231 & 49.1 & 94.4 & 52.0 \\
blind window & 317 & 90.6 & 96.9 & 93.6 \\
opening symbol & 270 & 46.0 & 82.3 & 56.0 \\
sofa & 539 & 88.2 & 96.6 & 91.3 \\
bed & 892 & 89.2 & 92.0 & 97.0 \\
chair & 4,318 & 84.3 & 93.8 & 89.9 \\
table & 2,285 & 76.1 & 90.6 & 84.0 \\
TV cabinet & 408 & 94.8 & 96.7 & 98.0 \\
wardrobe & 633 & 93.6 & 96.9 & 96.6 \\
cabinet & 2,127 & 79.2 & 88.7 & 89.3 \\
gas stove & 630 & 98.1 & 99.4 & 98.8 \\
sink & 3,919 & 88.6 & 94.5 & 93.8 \\
refrigerator & 520 & 95.0 & 96.9 & 98.0 \\
air conditioner & 1,244 & 88.1 & 98.0 & 89.9 \\
bath & 627 & 82.2 & 92.9 & 88.5 \\
bath tub & 353 & 87.9 & 93.3 & 94.3 \\
washing machine & 545 & 90.6 & 97.0 & 93.4 \\
squat toilet & 1,046 & 96.8 & 98.6 & 98.2 \\
urinal & 651 & 95.3 & 97.8 & 97.4 \\
toilet & 2,032 & 95.6 & 97.0 & 98.5 \\
stairs & 2,315 & 85.6 & 94.4 & 90.6 \\
elevator & 1,827 & 96.6 & 97.8 & 98.7 \\
escalator & 107 & 77.7 & 89.4 & 86.9 \\
\midrule
row chairs & 76 & 84.8 & 96.1 & 88.2 \\
parking spot & 303 & 94.4 & 97.2 & 97.1 \\
wall & 3,465 & 78.3 & 85.6 & 91.5 \\
curtain wall & 514 & 66.6 & 86.2 & 77.3 \\
railing & 654 & 69.7 & 87.1 & 80.0 \\
\midrule
\emph{thing} (30 classes) & 54,655 & 90.2 & 95.8 & 94.2 \\
\emph{stuff} (5 classes) & 5,012 & 77.3 & 86.8 & 89.0 \\
\midrule
\rowcolor{gray!15}
\textbf{Total} & 59,667 & 89.2 & 95.1 & 93.7 \\
\bottomrule
\end{tabular}
\caption{\textbf{Per-class results on the FloorPlanCAD test split} (conventional protocol). ``Instances'' indicates the number of ground-truth instances. The horizontal line separates the thing classes from the stuff classes. The thing, stuff, and total rows are computed from the TP, FP, FN, and IoU summed over their classes, as in the widely adopted implementation.}
\label{tab:perclass}
\end{table}

\section{Results on ArchCAD-400K}
\label{sec:supp-archcad}
We further evaluate DraftFormer on the publicly available 40K subset of ArchCAD-400K, using a random 70\%/10\%/20\% split for training, validation, and testing, respectively. The model architecture and training configuration follow the main paper, except that training is performed for 10 epochs.

\begin{table}[tb]
\centering
\footnotesize
\setlength{\tabcolsep}{5pt}
\begin{tabular}{@{}lrr@{}}
\toprule
Method & \multicolumn{1}{c}{PQ (conv.)} & \multicolumn{1}{c@{}}{PQ (def.-aligned)} \\
\midrule
CADTransformer & 64.3 & -- \\
SymPoint       & 67.7 & -- \\
SymPointV2     & 76.6 & -- \\
DPSS           & 81.1 & -- \\
SegCAD         & 82.7 & -- \\
\midrule
\rowcolor{gray!15}
\textbf{DraftFormer} & \textbf{89.8} & 83.2 \\
\bottomrule
\end{tabular}
\caption{\textbf{Results on the public 40K subset of ArchCAD-400K.} Baseline results are reproduced from SegCAD~\cite{liu_segcad_autcon27}, using the data split of that paper and the conventional evaluation protocol.}
\label{tab:archcad}
\end{table}

DraftFormer achieves 89.8 PQ under the conventional protocol and
83.2 PQ under the definition-aligned protocol
(Table~\ref{tab:archcad}), of which copy-family completion contributes 0.2 and 0.3 points, respectively.

\section{Additional Qualitative Results}
\label{sec:supp-qualitative}
Figures~\ref{fig:supp-gallery1} and~\ref{fig:supp-gallery2} present
six additional FloorPlanCAD test drawings, and
Fig.~\ref{fig:supp-archcad} presents three ArchCAD-400K examples.

\section{Evaluation Protocol Details}
\label{sec:supp-scorer}
\begin{lstlisting}[style=supp,float=tb,label=lst:inherited,
caption={\textbf{Widely adopted implementation} (matching loop of the SymPoint release). Markers (1)--(3) indicate the discrepancies.}]
def update(self, instances, target, lengths):
  tgt_labels, tgt_masks = ...   # unpack (elided)
  lengths = np.round(np.log(1 + lengths), 3)
  for tgt_label, tgt_mask in zip(tgt_labels,
                                 tgt_masks): # (1)
    if tgt_label == self.ignore_label: continue
    flag = False
    for instance in instances:
      src_label = instance["labels"]
      src_score = instance["scores"]
      if src_label == self.ignore_label: continue
      if src_score < self.min_obj_score: continue
      src_mask = instance["masks"]
      interArea = sum(lengths[np.logical_and(
          src_mask, tgt_mask)])
      unionArea = sum(lengths[np.logical_or(
          src_mask, tgt_mask)])
      iou = interArea / (unionArea + 1e-6)
      if iou >= self.IoU_thres:
        flag = True                          # (2)
        if tgt_label == src_label:
          self.tp_classes[tgt_label] += 1    # (3)
          self.tp_classes_values[tgt_label] += iou
        else:
          self.fp_classes[src_label] += 1    # (2)
    if not flag: self.fn_classes[tgt_label] += 1
\end{lstlisting}
\begin{lstlisting}[style=supp,float=tb,label=lst:aswritten,
caption={\textbf{Matching core of the definition-aligned protocol}
(simplified excerpt).}]
order = np.argsort(-pred_scores)  # by confidence
gt_matched = np.zeros(len(target_labels), bool)
for p in order:
  best_iou, best_t = 0.0, -1
  for t in valid_gt:
    if gt_matched[t]: continue    # one-to-one
    if target_labels[t] != pred_labels[p]: continue
    iou = log_length_iou(pred_masks[p],
                         target_masks[t])
    if iou > best_iou:
      best_iou, best_t = iou, t
  if best_t >= 0 and best_iou > 0.5:
    tp[pred_labels[p]] += 1
    tp_iou[pred_labels[p]] += best_iou
    gt_matched[best_t] = True
  else:
    fp[pred_labels[p]] += 1       # unmatched: FP
for t in valid_gt:
  if not gt_matched[t]:
    fn[target_labels[t]] += 1     # unmatched: FN
\end{lstlisting}
Section~4.2 of the main paper identifies three discrepancies between
the widely adopted PQ implementation and the published metric
definition. This section examines these inconsistencies through code excerpts and illustrative examples, and quantifies their impact on DraftFormer's evaluation results.

\paragraph{Widely adopted implementation.}
Listing~\ref{lst:inherited} presents the matching loop from the evaluation code released with SymPoint (\texttt{point\_wise\_\allowbreak eval.py}), which is reproduced by the conventional evaluation protocol. Each numbered marker corresponds to one discrepancy. (1)~Because the outer loop iterates over ground-truth instances, predictions whose IoU with every ground-truth instance is below the threshold are never evaluated and therefore do not contribute to the false-positive count. (2)~A prediction with an incorrect class label whose IoU with a ground-truth instance reaches the threshold is counted as a false positive (FP). However, the corresponding ground-truth instance is still marked as matched, preventing it from being counted as a false negative (FN). (3)~The implementation does not track which predictions or ground-truth instances have already been matched, allowing multiple predictions overlapping the same ground-truth instance to be counted as separate true positives (TPs).

\paragraph{Definition-aligned protocol.}
Listing~\ref{lst:aswritten} shows the matching procedure of the
definition-aligned protocol. Before one-to-one matching, an overlap-suppression step removes redundant same-class predictions, retaining higher-confidence predictions when their pairwise IoU exceeds 0.5. For DraftFormer, it changes no TP, FP, or FN count. The retrained VecFormer~\cite{wei_vecformer_neurips25} generates an average of 290.6 predictions per drawing, which decreases to 43.8 after overlap suppression. Accordingly, its definition-aligned PQ increases from 6.5 to 32.1 when overlap suppression is applied (Table~3 of the main paper). These results show that overlap suppression raises the definition-aligned PQ of methods producing redundant predictions.

\paragraph{Worked example.}
Table~\ref{tab:pq-example} illustrates the differences between the two evaluation protocols using four simplified prediction scenarios. The conventional protocol counts no FP for a prediction that
overlaps no ground truth (scene~1), no FN for a door predicted as a
window (scene~2), and two TPs for two predictions on a single door
(scenes~3a and~3b). Under the definition-aligned protocol, the near-identical duplicate is removed by overlap suppression (scene~3a), whereas the partially overlapping duplicate remains unmatched and is counted as an FP (scene~3b).

\begin{table}[tb]
\centering\footnotesize
\setlength{\tabcolsep}{3pt}
\begin{tabular*}{\columnwidth}{@{\extracolsep{\fill}}llcccc@{}}
\toprule
Scene & Protocol & TP & FP & FN & RQ \\
\midrule
1: prediction on no ground truth & conventional & 1 & 0 & 0 & 1.00 \\
 & definition-aligned & 1 & 1 & 0 & 0.67 \\
2: window on a door & conventional & 1 & 1 & 0 & 0.67 \\
 & definition-aligned & 1 & 1 & 1 & 0.50 \\
3a: near-identical duplicate & conventional & 2 & 0 & 1 & 0.80 \\
 & one-to-one only & 1 & 1 & 1 & 0.50 \\
 & definition-aligned & 1 & 0 & 1 & 0.67 \\
3b: partial duplicate & conventional & 2 & 0 & 1 & 0.80 \\
 & definition-aligned & 1 & 1 & 1 & 0.50 \\
\bottomrule
\end{tabular*}
\caption{\textbf{Four small scenes under the conventional and definition-aligned protocols.} ``One-to-one only'' omits the overlap suppression.}
\label{tab:pq-example}
\end{table}

\paragraph{Effect on DraftFormer.}
Both protocols yield 52,644 TPs, leaving SQ unchanged at 95.1. Consequently, the reduction in PQ from 89.2 to 81.1 is entirely attributable to the decrease in RQ. The conventional protocol counts 1,368 FPs and 5,655 FNs, and
the definition-aligned protocol counts 11,193 FPs and 7,023 FNs.

\paragraph{Effect of duplicated predictions.}
Table~\ref{tab:stress} isolates the effect of the missing one-to-one matching constraint by creating $K$ additional copies of each final DraftFormer prediction, each assigned a lower confidence score than the original prediction. Under the conventional protocol, PQ artificially increases from 89.2 to 91.5 with one additional duplicate per prediction and to 93.4 with eight duplicates. In contrast, the definition-aligned PQ remains unchanged at 81.1.

\begin{table}[tb]
\centering
\footnotesize
\setlength{\tabcolsep}{4pt}
\begin{tabular}{@{}lrrrrr@{}}
\toprule
& \multicolumn{4}{c}{conventional} & def.-aligned \\
\cmidrule(lr){2-5}\cmidrule(l){6-6}
Duplicates ($K$) & PQ & SQ & RQ & \multicolumn{1}{c}{TP} & PQ \\
\midrule
0 & 89.2 & 95.1 & 93.7 & 52{,}644 & 81.1 \\
1 & 91.5 & 95.1 & 96.2 & 105{,}288 & 81.1 \\
2 & 92.3 & 95.1 & 97.0 & 157{,}932 & 81.1 \\
4 & 92.9 & 95.1 & 97.7 & 263{,}220 & 81.1 \\
8 & 93.4 & 95.1 & 98.1 & 473{,}796 & 81.1 \\
\bottomrule
\end{tabular}
\caption{\textbf{Effect of duplicated predictions on the two protocols.} Each final prediction of DraftFormer is duplicated $K$ times.}
\label{tab:stress}
\end{table}

\FloatBarrier
\section{Memory Footprint and Training Time}
\label{sec:supp-training}
\begin{figure}[t]
\centering
\includegraphics[width=\columnwidth]{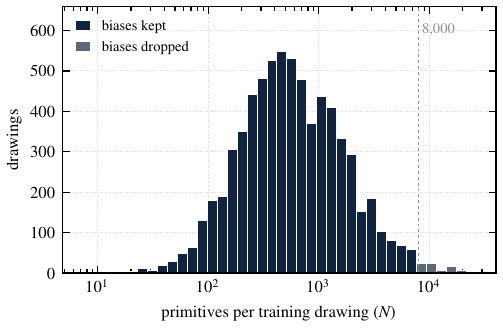}
\caption{\textbf{Drawing sizes in the training split} (log scale). The 89 drawings above the 8{,}000-primitive threshold (dotted) are shown in dark gray.}
\label{fig:supp-ndist}
\end{figure}

\begin{figure}[t]
\centering
\includegraphics[width=\columnwidth]{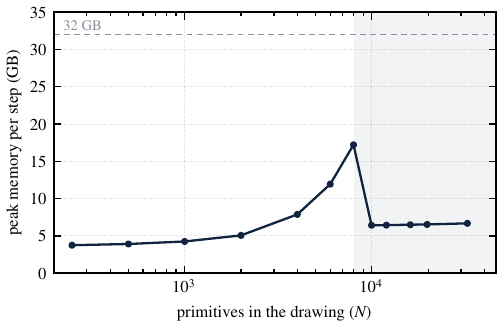}
\caption{\textbf{Peak memory of one training step against drawing size.} The two attention biases are disabled above 8{,}000 primitives (shaded). The dashed line marks the 32\,GB of GPU memory.}
\label{fig:supp-memory}
\end{figure}

\paragraph{Memory footprint.}
The geometric relation bias and the entity-index-gap bias (Sec.~3.4 of the main paper) each require an $N{\times}N$ matrix for a drawing containing $N$ primitives. To limit memory consumption, both biases are disabled for drawings containing more than 8{,}000 primitives during training and evaluation (Fig.~\ref{fig:supp-ndist}). This threshold is a conservative choice rather than a tuned value, and 89 of the 6{,}965 training drawings (1.3\%) exceed it. Drawing-wide self-attention remains enabled for all drawings. With both attention biases enabled, peak GPU memory increases approximately quadratically with the number of primitives, reaching 17.2\,GB near the 8{,}000-primitive threshold (Fig.~\ref{fig:supp-memory}). After the biases are disabled, memory consumption decreases substantially. Even the largest training drawing, containing 32{,}416 primitives, requires only 6.7\,GB.

\paragraph{Training and inference settings.}
In addition to the settings of Sec.~4.1 of the main paper, we decay the learning rate to 5\% of its initial value, evaluate using an exponential moving average (EMA) of model parameters with a decay factor of 0.999, and employ class-balanced drawing sampling during training. In the raster branch, the $64\times64$ ViT feature map is projected to 256 channels and upsampled to $256\times256$. Two successive average-pooling operations then produce three feature maps at different spatial resolutions. During inference, predictions with a
confidence score (class probability multiplied by the predicted IoU)
below 0.2 are discarded, and each primitive is assigned to the
prediction with the highest product of confidence score and mask
probability~\cite{cheng_mask2former_cvpr22}. Predictions retaining fewer than 80\% of their originally assigned mask primitives are discarded. This procedure ensures that the final instance predictions are non-overlapping.

\begin{figure}[t]
\centering
\includegraphics[width=\columnwidth]{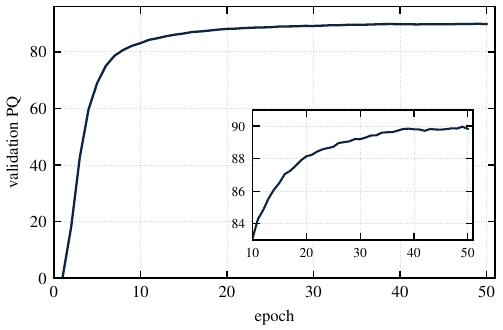}
\caption{\textbf{Validation PQ during training} (conventional protocol, without copy-family completion). The inset shows epochs 10--50.}
\label{fig:supp-traincurve}
\end{figure}

\paragraph{Training time.}
Validation PQ approaches a plateau before the final epoch (Fig.~\ref{fig:supp-traincurve}). We select the checkpoint achieving the highest validation PQ for test evaluation. Training for 50 epochs takes approximately 12\,h\,35\,min on a single NVIDIA RTX 5090 GPU.

\section{Computational Efficiency}
\label{sec:supp-efficiency}
\begin{table}[tb]
\centering
\footnotesize
\setlength{\tabcolsep}{5pt}
\begin{tabular}{@{}lrrrr@{}}
\toprule
& & \multicolumn{3}{c@{}}{Inference time (ms)} \\
\cmidrule(l){3-5}
Primitives per drawing & \multicolumn{1}{c}{Drawings} & \multicolumn{1}{c}{Mean} & \multicolumn{1}{c}{Median} & \multicolumn{1}{c@{}}{Max} \\
\midrule
$N < 1{,}000$                  & 2{,}696 &  22.9 &  22.6 &  27.7 \\
$1{,}000 \le N < 4{,}000$      &   988 &  37.3 &  32.5 &  84.4 \\
$4{,}000 \le N \le 8{,}000$    &    99 & 142.6 & 128.1 & 260.8 \\
$N > 8{,}000$                  &    44 &  55.4 &  49.2 & 117.1 \\
\midrule
All                            & 3{,}827 &  30.1 &  23.2 & 260.8 \\
\bottomrule
\end{tabular}
\caption{\textbf{Inference time per drawing, by drawing size} (FloorPlanCAD test split, single NVIDIA RTX 5090 GPU).}
\label{tab:efficiency}
\end{table}

\begin{figure}[t]
\centering
\includegraphics[width=\columnwidth]{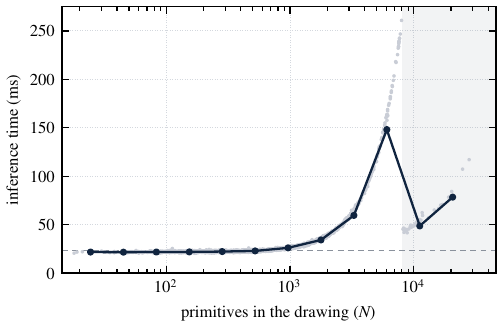}
\caption{\textbf{Inference time against drawing size.} One point per test drawing. Solid line: median per size bin. Dashed line: overall median. Shaded: drawings above 8{,}000 primitives.}
\label{fig:supp-latency}
\end{figure}

DraftFormer contains 97.7 million parameters. The inference time per
drawing is 23.2\,ms at the median and 30.1\,ms on average
(Table~\ref{tab:efficiency}, Fig.~\ref{fig:supp-latency}). Copy-family
completion runs on the CPU after model inference and requires 21\,ms
per drawing on average.

\section{Copy-Family Completion: Details}
\label{sec:supp-cfc}
\paragraph{Procedure.}
Following the procedure described in Sec.~3.5 of the main paper, we consider only exemplars containing 3--400 primitives and process them in descending order of prediction confidence. Within each exemplar, we select as the exemplar primitive the one whose length occurs least frequently among primitives of the same type in the drawing. The geometric tolerance for primitive lengths and positions is set to 0.005\% of the drawing's side length. A candidate placement is verified when the length-weighted proportion of matched exemplar primitives reaches at least 99\%, using $\log(1{+}L)$ as the weight for a primitive of length $L$. Matches must involve primitives of the same geometric type. Each recovered instance is assigned a confidence score equal to 0.99 times that of its exemplar.

\paragraph{Settings.}
The thresholds $\tau{=}0.8$ and $\phi{=}0.5$ were selected on the validation split by evaluating 15 parameter combinations ($\tau \in \{0.5, 0.6, 0.7, 0.8, 0.85\}$ and $\phi \in \{1/3, 1/2, 2/3\}$). These values were then kept fixed across all experiments.

\paragraph{Effect of copy-family completion.}
On the FloorPlanCAD test split, copy-family completion affects 158 of the 3{,}827 drawings, adding 461 instances and extending 50 partially predicted instances (Table~\ref{tab:cfc-protocols}). This corresponds to a 0.3-point improvement in definition-aligned PQ over the entire test split.

\begin{table}[tb]
\centering\footnotesize
\begin{tabular*}{\columnwidth}{@{\extracolsep{\fill}}lrrrr@{}}
\toprule
 & \multicolumn{2}{c}{validation} & \multicolumn{2}{c@{}}{test} \\
\cmidrule(lr){2-3}\cmidrule(l){4-5}
 & conv. & def.-aligned & conv. & def.-aligned \\
\midrule
$\Delta$TP & $+30$ & $+30$ & $+396$ & $+396$ \\
$\Delta$FP & $0$ & $+8$ & $+2$ & $+63$ \\
$\Delta$FN & $-30$ & $-30$ & $-398$ & $-396$ \\
$\Delta$PQ & $+0.11$ & $+0.09$ & $+0.36$ & $+0.31$ \\
\bottomrule
\end{tabular*}
\caption{\textbf{Effect of copy-family completion under both protocols.}}
\label{tab:cfc-protocols}
\end{table}

\begin{figure*}[tb]
\centering
\includegraphics[width=\textwidth]{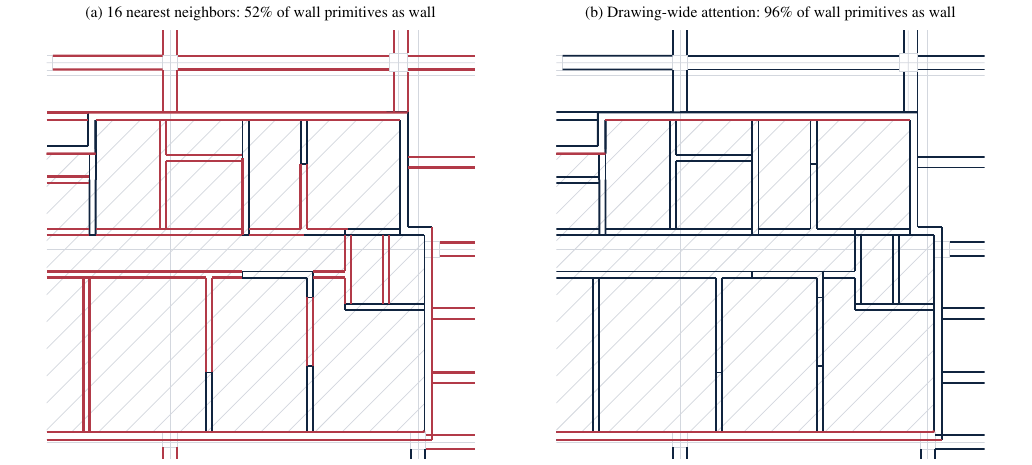}
\caption{\textbf{Comparison of wall classification under local and drawing-wide attention.} Navy indicates correctly classified wall primitives, red indicates misclassified wall primitives, and gray indicates other primitives. The example is selected from the validation split based on the largest difference in wall-classification accuracy between the two models.}
\label{fig:attn-walls}
\end{figure*}
\paragraph{Application to other predictions.}
Applied to the predictions of the retrained VecFormer (Table~3 of the
main paper), copy-family completion increases the definition-aligned
PQ by 0.3 points, while the conventional PQ changes by less than 0.1
points.

\section{Analysis of Drawing-Wide Attention and Shape-Aligned Sampling}
\label{sec:supp-attn}
\paragraph{Drawing-wide attention.}
Table~\ref{tab:attn-val} compares
drawing-wide attention with attention over the 16 nearest spatial
neighbors on the validation split (Sec.~4.4 of the main paper). Drawing-wide attention provides larger improvements for stuff classes (+3.2 PQ) than for thing classes (+0.6 PQ). The improvement is particularly pronounced for wall primitives (+1.8 percentage points in per-primitive accuracy) and for line primitives (+1.6 points), compared with arc primitives (+0.1 points). In the example of Fig.~\ref{fig:attn-walls}, local attention with 16 nearest neighbors misclassifies many long wall primitives, whereas drawing-wide attention yields more consistent wall predictions.

\begin{table}[tb]
\centering\footnotesize
\setlength{\tabcolsep}{3pt}
\begin{tabular*}{\columnwidth}{@{\extracolsep{\fill}}lrrr@{}}
\toprule
 & drawing-wide & 16-NN & $\Delta$ \\
\midrule
PQ (all) & 90.30 & 89.46 & $+0.84$ \\
PQ (thing) & 91.38 & 90.76 & $+0.62$ \\
PQ (stuff) & 78.91 & 75.71 & $+3.20$ \\
\midrule
\multicolumn{4}{@{}l}{\emph{Per-primitive accuracy, stuff classes}} \\
wall & 88.53 & 86.76 & $+1.77$ \\
curtain wall & 78.11 & 77.46 & $+0.65$ \\
railing & 64.61 & 63.99 & $+0.62$ \\
parking spot & 99.63 & 99.47 & $+0.16$ \\
row chairs & 98.92 & 98.92 & $0.00$ \\
\bottomrule
\end{tabular*}
\caption{\textbf{Drawing-wide attention against 16 nearest neighbors} on the validation split, conventional protocol, without copy-family completion.}
\label{tab:attn-val}
\end{table}

\paragraph{Shape-aligned sampling.}
Table~\ref{tab:ref-span} evaluates the benefit of shape-aligned sampling by comparing 16 reference points distributed along each primitive with a single reference point at its center, using the validation split. Primitives are grouped by the number of image patches, the $16\times16$-pixel cells of the ViT feature map, that their reference points span. The largest improvement is observed for primitives spanning 9--16 image patches, where shape-aligned sampling increases per-primitive accuracy by 1.2 percentage points.

\begin{table}[tb]
\centering\footnotesize
\begin{tabular*}{\columnwidth}{@{\extracolsep{\fill}}lrrrr@{}}
\toprule
Patches spanned & share & 16 points & 1 point & $\Delta$ \\
\midrule
1 & 36.5\% & 84.07 & 83.32 & $+0.75$ \\
2 & 20.5\% & 92.98 & 92.80 & $+0.18$ \\
3--4 & 17.0\% & 91.79 & 91.54 & $+0.25$ \\
5--8 & 12.4\% & 92.91 & 92.48 & $+0.43$ \\
9--16 & 13.5\% & 94.36 & 93.14 & $+1.22$ \\
\bottomrule
\end{tabular*}
\caption{\textbf{Per-primitive accuracy by the number of image patches spanned by the 16 reference points} on the validation split, without copy-family completion.}
\label{tab:ref-span}
\end{table}


{\small
\begin{thebibliography}{59}
\providecommand{\natexlab}[1]{#1}
\providecommand{\url}[1]{\texttt{#1}}
\expandafter\ifx\csname urlstyle\endcsname\relax
  \providecommand{\doi}[1]{doi: #1}\else
  \providecommand{\doi}{doi: \begingroup \urlstyle{rm}\Url}\fi

\bibitem[Amini-Naieni and Zisserman(2026)]{amininaieni_countgdpp_cvpr26}
Niki Amini-Naieni and Andrew Zisserman.
\newblock {CountGD++}: Generalized prompting for open-world counting.
\newblock In \emph{CVPR}, 2026.

\bibitem[Carion et~al.(2020)Carion, Massa, Synnaeve, Usunier, Kirillov, and
  Zagoruyko]{carion_detr_eccv20}
Nicolas Carion, Francisco Massa, Gabriel Synnaeve, Nicolas Usunier, Alexander
  Kirillov, and Sergey Zagoruyko.
\newblock End-to-end object detection with transformers.
\newblock In \emph{ECCV}, 2020.

\bibitem[Chen et~al.(2022)Chen, Qian, and Furukawa]{chen_heat_cvpr22}
Jiacheng Chen, Yiming Qian, and Yasutaka Furukawa.
\newblock {HEAT}: Holistic edge attention transformer for structured
  reconstruction.
\newblock In \emph{CVPR}, 2022.

\bibitem[Chen et~al.(2026)Chen, Wang, Xin, Zhang, and
  Ding]{chen_polarsym_arxiv26}
Kerui Chen, Yiqing Wang, Kangzhou Xin, Qinghan Zhang, and Songyang Ding.
\newblock {PolarSym}: Polar geometry-aware attention for {CAD} floorplan
  parsing.
\newblock \emph{arXiv preprint arXiv:2608.11793}, 2026.

\bibitem[Chen et~al.(2016)Chen, Xu, Zhang, and
  Guestrin]{chen_checkpoint_arxiv16}
Tianqi Chen, Bing Xu, Chiyuan Zhang, and Carlos Guestrin.
\newblock Training deep nets with sublinear memory cost.
\newblock \emph{arXiv preprint arXiv:1604.06174}, 2016.

\bibitem[Cheng et~al.(2021)Cheng, Schwing, and
  Kirillov]{cheng_maskformer_neurips21}
Bowen Cheng, Alexander~G. Schwing, and Alexander Kirillov.
\newblock Per-pixel classification is not all you need for semantic
  segmentation.
\newblock In \emph{NeurIPS}, 2021.

\bibitem[Cheng et~al.(2022)Cheng, Misra, Schwing, Kirillov, and
  Girdhar]{cheng_mask2former_cvpr22}
Bowen Cheng, Ishan Misra, Alexander~G. Schwing, Alexander Kirillov, and Rohit
  Girdhar.
\newblock Masked-attention mask transformer for universal image segmentation.
\newblock In \emph{CVPR}, 2022.

\bibitem[Dao(2024)]{dao_flashattention2_iclr24}
Tri Dao.
\newblock {FlashAttention-2}: Faster attention with better parallelism and work
  partitioning.
\newblock In \emph{ICLR}, 2024.

\bibitem[Dao et~al.(2022)Dao, Fu, Ermon, Rudra, and
  R{\'e}]{dao_flashattention_neurips22}
Tri Dao, Daniel~Y. Fu, Stefano Ermon, Atri Rudra, and Christopher R{\'e}.
\newblock Flashattention: Fast and memory-efficient exact attention with
  io-awareness.
\newblock In \emph{NeurIPS}, 2022.

\bibitem[Dosovitskiy et~al.(2021)Dosovitskiy, Beyer, Kolesnikov, Weissenborn,
  Zhai, Unterthiner, Dehghani, Minderer, Heigold, Gelly, Uszkoreit, and
  Houlsby]{dosovitskiy_vit_iclr21}
Alexey Dosovitskiy, Lucas Beyer, Alexander Kolesnikov, Dirk Weissenborn,
  Xiaohua Zhai, Thomas Unterthiner, Mostafa Dehghani, Matthias Minderer, Georg
  Heigold, Sylvain Gelly, Jakob Uszkoreit, and Neil Houlsby.
\newblock An image is worth 16x16 words: Transformers for image recognition at
  scale.
\newblock In \emph{ICLR}, 2021.

\bibitem[Fan et~al.(2021)Fan, Zhu, Li, Chen, Zhu, and
  Tan]{fan_floorplancad_iccv21}
Zhiwen Fan, Lingjie Zhu, Honghua Li, Xiaohao Chen, Siyu Zhu, and Ping Tan.
\newblock Floorplancad: A large-scale {CAD} drawing dataset for panoptic symbol
  spotting.
\newblock In \emph{ICCV}, 2021.

\bibitem[Fan et~al.(2022)Fan, Chen, Wang, and Wang]{cadtransformer_cvpr22}
Zhiwen Fan, Tianlong Chen, Peihao Wang, and Zhangyang Wang.
\newblock {CADTransformer}: Panoptic symbol spotting transformer for {CAD}
  drawings.
\newblock In \emph{CVPR}, 2022.

\bibitem[Gkioxari et~al.(2019)Gkioxari, Malik, and
  Johnson]{gkioxari_meshrcnn_iccv19}
Georgia Gkioxari, Jitendra Malik, and Justin Johnson.
\newblock Mesh {R-CNN}.
\newblock In \emph{ICCV}, 2019.

\bibitem[Gong et~al.(2026)Gong, Li, Du, and Ye]{gong_textcad_arxiv26}
Yan Gong, Bohao Li, Bowen Du, and Junchen Ye.
\newblock Text-aided multi-modal panoptic symbol spotting for {CAD} floor plan
  drawings.
\newblock \emph{arXiv preprint arXiv:2607.12678}, 2026.

\bibitem[He et~al.(2017)He, Gkioxari, Doll{\'a}r, and
  Girshick]{he_maskrcnn_iccv17}
Kaiming He, Georgia Gkioxari, Piotr Doll{\'a}r, and Ross Girshick.
\newblock Mask {R-CNN}.
\newblock In \emph{ICCV}, 2017.

\bibitem[Huang et~al.(2020)Huang, Liu, Chen, and Bai]{huang_epnet_eccv20}
Tengteng Huang, Zhe Liu, Xiwu Chen, and Xiang Bai.
\newblock Epnet: Enhancing point features with image semantics for 3d object
  detection.
\newblock In \emph{ECCV}, 2020.

\bibitem[Jaderberg et~al.(2015)Jaderberg, Simonyan, Zisserman, and
  Kavukcuoglu]{jaderberg_stn_neurips15}
Max Jaderberg, Karen Simonyan, Andrew Zisserman, and Koray Kavukcuoglu.
\newblock Spatial transformer networks.
\newblock In \emph{NeurIPS}, 2015.

\bibitem[Kerssies et~al.(2025)Kerssies, Cavagnero, Hermans, Norouzi, Averta,
  Leibe, Dubbelman, and de~Geus]{kerssies_eomt_cvpr25}
Tommie Kerssies, Niccol{\`o} Cavagnero, Alexander Hermans, Narges Norouzi,
  Giuseppe Averta, Bastian Leibe, Gijs Dubbelman, and Daan de Geus.
\newblock Your {ViT} is secretly an image segmentation model.
\newblock In \emph{CVPR}, 2025.

\bibitem[Kirillov et~al.(2019{\natexlab{a}})Kirillov, Girshick, He, and
  Doll\'ar]{kirillov_panopticfpn_cvpr19}
Alexander Kirillov, Ross Girshick, Kaiming He, and Piotr Doll\'ar.
\newblock Panoptic feature pyramid networks.
\newblock In \emph{CVPR}, 2019{\natexlab{a}}.

\bibitem[Kirillov et~al.(2019{\natexlab{b}})Kirillov, He, Girshick, Rother, and
  Doll\'ar]{kirillov_panoptic_cvpr19}
Alexander Kirillov, Kaiming He, Ross Girshick, Carsten Rother, and Piotr
  Doll\'ar.
\newblock Panoptic segmentation.
\newblock In \emph{CVPR}, 2019{\natexlab{b}}.

\bibitem[Kirillov et~al.(2020)Kirillov, Wu, He, and
  Girshick]{kirillov_pointrend_cvpr20}
Alexander Kirillov, Yuxin Wu, Kaiming He, and Ross Girshick.
\newblock Pointrend: Image segmentation as rendering.
\newblock In \emph{CVPR}, 2020.

\bibitem[Li et~al.(2022)Li, Mao, Girshick, and He]{li_vitdet_eccv22}
Yanghao Li, Hanzi Mao, Ross Girshick, and Kaiming He.
\newblock Exploring plain vision transformer backbones for object detection.
\newblock In \emph{ECCV}, 2022.

\bibitem[Liu et~al.(2017)Liu, Wu, Kohli, and Furukawa]{liu_r2v_iccv17}
Chen Liu, Jiajun Wu, Pushmeet Kohli, and Yasutaka Furukawa.
\newblock Raster-to-vector: Revisiting floorplan transformation.
\newblock In \emph{ICCV}, pages 2214--2222, 2017.

\bibitem[Liu et~al.(2024{\natexlab{a}})Liu, Yang, Wang, Yu, and
  Zhang]{liu_sympoint_iclr24}
Wenlong Liu, Tianyu Yang, Yuhan Wang, Qizhi Yu, and Lei Zhang.
\newblock Symbol as points: Panoptic symbol spotting via point-based
  representation.
\newblock In \emph{ICLR}, 2024{\natexlab{a}}.

\bibitem[Liu et~al.(2024{\natexlab{b}})Liu, Yang, Yu, and
  Zhang]{sympointv2_arxiv24}
Wenlong Liu, Tianyu Yang, Qizhi Yu, and Lei Zhang.
\newblock {SymPoint} revolutionized: Boosting panoptic symbol spotting with
  layer feature enhancement.
\newblock \emph{arXiv preprint arXiv:2407.01928}, 2024{\natexlab{b}}.

\bibitem[Liu et~al.(2026)Liu, Gong, Li, Huang, Du, Ye, and
  Xu]{liu_textenhanced_besc25}
Xianlin Liu, Yan Gong, Bohao Li, Jiajing Huang, Bowen Du, Junchen Ye, and Liyan
  Xu.
\newblock Text-enhanced panoptic symbol spotting in {CAD} drawings.
\newblock In \emph{Behavioural and Social Computing (BESC 2025), Lecture Notes
  in Computer Science}, pages 410--423. Springer Nature Singapore, 2026.

\bibitem[Liu et~al.(2020)Liu, Chen, Shen, He, Jin, and Wang]{liu_abcnet_cvpr20}
Yuliang Liu, Hao Chen, Chunhua Shen, Tong He, Lianwen Jin, and Liangwei Wang.
\newblock {ABCNet}: Real-time scene text spotting with adaptive
  {B}\'ezier-curve network.
\newblock In \emph{CVPR}, pages 9806--9815, 2020.

\bibitem[Liu et~al.(2021)Liu, Lin, Cao, Hu, Wei, Zhang, Lin, and
  Guo]{liu_swin_iccv21}
Ze Liu, Yutong Lin, Yue Cao, Han Hu, Yixuan Wei, Zheng Zhang, Stephen Lin, and
  Baining Guo.
\newblock Swin transformer: Hierarchical vision transformer using shifted
  windows.
\newblock In \emph{ICCV}, pages 9992--10002, 2021.

\bibitem[Liu et~al.(2027)Liu, Zhang, Huang, Lu, Luo, and
  Zhao]{liu_segcad_autcon27}
Zhengjie Liu, Jianing Zhang, Zhaoqi Huang, Yujie Lu, Ruifeng Luo, and Xianzhong
  Zhao.
\newblock Vector-level panoptic symbol spotting for {CAD} drawing
  understanding.
\newblock \emph{Automation in Construction}, 193:\penalty0 107286, 2027.
\newblock Online 26 September 2026.

\bibitem[Loshchilov and Hutter(2017)]{loshchilov_sgdr_iclr17}
Ilya Loshchilov and Frank Hutter.
\newblock {SGDR}: Stochastic gradient descent with warm restarts.
\newblock In \emph{ICLR}, 2017.

\bibitem[Loshchilov and Hutter(2019)]{loshchilov_adamw_iclr19}
Ilya Loshchilov and Frank Hutter.
\newblock Decoupled weight decay regularization.
\newblock In \emph{ICLR}, 2019.

\bibitem[Luo et~al.(2025)Luo, Liu, Cheng, Wang, Wang, Wei, Wang, Li, Chai,
  Cheng, Ye, Wang, Zhang, Qiao, Zhang, and Zhao]{luo_archcad_neurips25}
Ruifeng Luo, Zhengjie Liu, Tianxiao Cheng, Jie Wang, Tongjie Wang, Xingguang
  Wei, Haomin Wang, YanPeng Li, Fu Chai, Fei Cheng, Shenglong Ye, Wenhai Wang,
  Yanting Zhang, Yu Qiao, Hongjie Zhang, and Xianzhong Zhao.
\newblock {ArchCAD-400K}: A large-scale {CAD} drawings dataset and new baseline
  for panoptic symbol spotting.
\newblock In \emph{NeurIPS}, 2025.

\bibitem[Padilla et~al.(2021)Padilla, Passos, Dias, Netto, and
  da~Silva]{padilla_detmetrics_electronics21}
Rafael Padilla, Wesley~L. Passos, Thadeu L.~B. Dias, Sergio~L. Netto, and
  Eduardo A.~B. da Silva.
\newblock A comparative analysis of object detection metrics with a companion
  open-source toolkit.
\newblock \emph{Electronics}, 10\penalty0 (3):\penalty0 279, 2021.

\bibitem[Rabe and Staats(2021)]{rabe_attention_memory_arxiv21}
Markus~N. Rabe and Charles Staats.
\newblock Self-attention does not need {$O(n^2)$} memory.
\newblock \emph{arXiv preprint arXiv:2112.05682}, 2021.

\bibitem[Raffel et~al.(2020)Raffel, Shazeer, Roberts, Lee, Narang, Matena,
  Zhou, Li, and Liu]{raffel_t5_jmlr20}
Colin Raffel, Noam Shazeer, Adam Roberts, Katherine Lee, Sharan Narang, Michael
  Matena, Yanqi Zhou, Wei Li, and Peter~J. Liu.
\newblock Exploring the limits of transfer learning with a unified text-to-text
  transformer.
\newblock \emph{JMLR}, 21\penalty0 (140), 2020.

\bibitem[Russakovsky et~al.(2015)Russakovsky, Deng, Su, Krause, Satheesh, Ma,
  Huang, Karpathy, Khosla, Bernstein, Berg, and
  Fei-Fei]{russakovsky_imagenet_ijcv15}
Olga Russakovsky, Jia Deng, Hao Su, Jonathan Krause, Sanjeev Satheesh, Sean Ma,
  Zhiheng Huang, Andrej Karpathy, Aditya Khosla, Michael Bernstein,
  Alexander~C. Berg, and Li Fei-Fei.
\newblock {ImageNet} large scale visual recognition challenge.
\newblock \emph{IJCV}, 115\penalty0 (3):\penalty0 211--252, 2015.

\bibitem[Shaw et~al.(2018)Shaw, Uszkoreit, and Vaswani]{shaw_relpos_naacl18}
Peter Shaw, Jakob Uszkoreit, and Ashish Vaswani.
\newblock Self-attention with relative position representations.
\newblock In \emph{NAACL}, 2018.

\bibitem[Sim{\'e}oni et~al.(2025)Sim{\'e}oni, Vo, Seitzer, Baldassarre, Oquab,
  Jose, Khalidov, Szafraniec, Yi, Ramamonjisoa, Massa, Haziza, Wehrstedt, Wang,
  Darcet, Moutakanni, Sentana, Roberts, Vedaldi, Tolan, Brandt, Couprie,
  Mairal, J{\'e}gou, Labatut, and Bojanowski]{simeoni_dinov3_arxiv25}
Oriane Sim{\'e}oni, Huy~V. Vo, Maximilian Seitzer, Federico Baldassarre, Maxime
  Oquab, Cijo Jose, Vasil Khalidov, Marc Szafraniec, Seungeun Yi, Micha{\"e}l
  Ramamonjisoa, Francisco Massa, Daniel Haziza, Luca Wehrstedt, Jianyuan Wang,
  Timoth{\'e}e Darcet, Th{\'e}o Moutakanni, Leonel Sentana, Claire Roberts,
  Andrea Vedaldi, Jamie Tolan, John Brandt, Camille Couprie, Julien Mairal,
  Herv{\'e} J{\'e}gou, Patrick Labatut, and Piotr Bojanowski.
\newblock {DINOv3}.
\newblock \emph{arXiv preprint arXiv:2508.10104}, 2025.

\bibitem[Su et~al.(2024)Su, Ahmed, Lu, Pan, Bo, and
  Liu]{su_rope_neurocomputing24}
Jianlin Su, Murtadha Ahmed, Yu Lu, Shengfeng Pan, Wen Bo, and Yunfeng Liu.
\newblock {RoFormer}: Enhanced transformer with rotary position embedding.
\newblock \emph{Neurocomputing}, 568:\penalty0 127063, 2024.

\bibitem[Touvron et~al.(2021)Touvron, Cord, Douze, Massa, Sablayrolles, and
  J{\'e}gou]{touvron_deit_icml21}
Hugo Touvron, Matthieu Cord, Matthijs Douze, Francisco Massa, Alexandre
  Sablayrolles, and Herv{\'e} J{\'e}gou.
\newblock Training data-efficient image transformers \& distillation through
  attention.
\newblock In \emph{ICML}, 2021.

\bibitem[Urbieta et~al.(2023)Urbieta, Urbieta, Laborde, Villarreal, and
  Rossi]{urbieta_plans2bim_jobe23}
Martin Urbieta, Matias Urbieta, Tomas Laborde, Guillermo Villarreal, and
  Gustavo Rossi.
\newblock Generating {BIM} model from structural and architectural plans using
  artificial intelligence.
\newblock \emph{Journal of Building Engineering}, 78:\penalty0 107672, 2023.

\bibitem[Vaswani et~al.(2017)Vaswani, Shazeer, Parmar, Uszkoreit, Jones, Gomez,
  Kaiser, and Polosukhin]{vaswani_transformer_neurips17}
Ashish Vaswani, Noam Shazeer, Niki Parmar, Jakob Uszkoreit, Llion Jones,
  Aidan~N. Gomez, {\L}ukasz Kaiser, and Illia Polosukhin.
\newblock Attention is all you need.
\newblock In \emph{NeurIPS}, 2017.

\bibitem[Wang et~al.(2021)Wang, Sun, Cheng, Jiang, Deng, Zhao, Liu, Mu, Tan,
  Wang, Liu, and Xiao]{wang_hrnet_tpami21}
Jingdong Wang, Ke Sun, Tianheng Cheng, Borui Jiang, Chaorui Deng, Yang Zhao,
  Dong Liu, Yadong Mu, Mingkui Tan, Xinggang Wang, Wenyu Liu, and Bin Xiao.
\newblock Deep high-resolution representation learning for visual recognition.
\newblock \emph{IEEE TPAMI}, 43\penalty0 (10):\penalty0 3349--3364, 2021.

\bibitem[Wang et~al.(2025{\natexlab{a}})Wang, Zheng, Hu, Zhu, Yu, and
  Zhou]{wang_cad2program_aaai25}
Xilin Wang, Jia Zheng, Yuanchao Hu, Hao Zhu, Qian Yu, and Zihan Zhou.
\newblock From {2D} {CAD} drawings to {3D} parametric models: A vision-language
  approach.
\newblock In \emph{AAAI}, 2025{\natexlab{a}}.

\bibitem[Wang et~al.(2025{\natexlab{b}})Wang, Xing, Wu, and
  Shang]{wang_clipsampling_jcce25}
Yumeng Wang, Jici Xing, Longyong Wu, and Jianga Shang.
\newblock Enhanced semantic recognition of architectural floor plan recognition
  using {CLIP} and advanced sampling strategy.
\newblock \emph{Journal of Computing in Civil Engineering}, 39\penalty0
  (6):\penalty0 04025095, 2025{\natexlab{b}}.

\bibitem[Wei et~al.(2025)Wei, Wang, Ye, Luo, Zhang, Gu, Dai, Qiao, Wang, and
  Zhang]{wei_vecformer_neurips25}
Xingguang Wei, Haomin Wang, Shenglong Ye, Ruifeng Luo, Yanting Zhang, Lixin Gu,
  Jifeng Dai, Yu Qiao, Wenhai Wang, and Hongjie Zhang.
\newblock Point or line? using line-based representation for panoptic symbol
  spotting in {CAD} drawings.
\newblock In \emph{NeurIPS}, 2025.

\bibitem[Wu et~al.(2022)Wu, Lao, Jiang, Liu, and Zhao]{wu_ptv2_neurips22}
Xiaoyang Wu, Yixing Lao, Li Jiang, Xihui Liu, and Hengshuang Zhao.
\newblock Point transformer {V2}: Grouped vector attention and partition-based
  pooling.
\newblock In \emph{NeurIPS}, 2022.

\bibitem[Wu et~al.(2024)Wu, Jiang, Wang, Liu, Liu, Qiao, Ouyang, He, and
  Zhao]{wu_ptv3_cvpr24}
Xiaoyang Wu, Li Jiang, Peng-Shuai Wang, Zhijian Liu, Xihui Liu, Yu Qiao, Wanli
  Ouyang, Tong He, and Hengshuang Zhao.
\newblock Point transformer {V3}: Simpler, faster, stronger.
\newblock In \emph{CVPR}, 2024.

\bibitem[Xing et~al.(2026)Xing, Gao, Zeng, Shang, Han, Tao, and
  Liu]{xing_region}
Jici Xing, Guowei Gao, Tianyi Zeng, Jianga Shang, Yu Han, Zhenghua Tao, and
  Guoying Liu.
\newblock Multimodal integration for advanced floor plan symbol spotting.
\newblock \emph{Automation in Construction}, 181:\penalty0 106659, 2026.

\bibitem[Xiong et~al.(2019)Xiong, Liao, Zhao, Hu, Bai, Yumer, and
  Urtasun]{xiong_upsnet_cvpr19}
Yuwen Xiong, Renjie Liao, Hengshuang Zhao, Rui Hu, Min Bai, Ersin Yumer, and
  Raquel Urtasun.
\newblock {UPSNet}: A unified panoptic segmentation network.
\newblock In \emph{CVPR}, 2019.

\bibitem[Xu et~al.(2026)Xu, Wang, Liu, Xu, Lau, Xu, and Hu]{xu_tempfit_arxiv26}
Honghao Xu, Hao Wang, Xiang Liu, Juzhan Xu, Manfred Lau, Kai Xu, and Ruizhen
  Hu.
\newblock {TempFit}: Panoptic symbol spotting via template fitting.
\newblock \emph{ACM Transactions on Graphics}, 45\penalty0 (6):\penalty0 1--14,
  2026.

\bibitem[Xu et~al.(2025)Xu, Jha, Mehadi, and Mandal]{xu_floorplan_survey_aic25}
Zhongguo Xu, Naresh Jha, Syed Mehadi, and Mrinal Mandal.
\newblock Automatic floor plan analysis: Datasets, methods, and applications
  (2000--2025).
\newblock \emph{Automation in Construction}, 178:\penalty0 106378, 2025.

\bibitem[Yang et~al.(2026)Yang, Mu, Zhang, Zhang, Zhang, Xu, and
  Zhang]{cadspotting_arxiv24}
Fuyi Yang, Jiazuo Mu, Mingqian Zhang, Yanshun Zhang, Junxiong Zhang, Lan Xu,
  and Yingliang Zhang.
\newblock {CADSpotting}: Robust panoptic symbol spotting on large-scale {CAD}
  drawings.
\newblock \emph{Computational Visual Media}, 12\penalty0 (4):\penalty0
  1127--1149, 2026.

\bibitem[Ying et~al.(2021)Ying, Cai, Luo, Zheng, Ke, He, Shen, and
  Liu]{ying_graphormer_neurips21}
Chengxuan Ying, Tianle Cai, Shengjie Luo, Shuxin Zheng, Guolin Ke, Di He,
  Yanming Shen, and Tie-Yan Liu.
\newblock Do transformers really perform badly for graph representation?
\newblock In \emph{NeurIPS}, 2021.

\bibitem[Yue et~al.(2023)Yue, Kontogianni, Schindler, and
  Engelmann]{yue_roomformer_cvpr23}
Yuanwen Yue, Theodora Kontogianni, Konrad Schindler, and Francis Engelmann.
\newblock Connecting the dots: Floorplan reconstruction using two-level
  queries.
\newblock In \emph{CVPR}, 2023.

\bibitem[Zhao et~al.(2021)Zhao, Jiang, Jia, Torr, and
  Koltun]{zhao_pointtransformer_iccv21}
Hengshuang Zhao, Li Jiang, Jiaya Jia, Philip Torr, and Vladlen Koltun.
\newblock Point transformer.
\newblock In \emph{ICCV}, 2021.

\bibitem[Zheng et~al.(2022)Zheng, Li, Zhu, Li, Petzold, and
  Tan]{zheng_gatcadnet_cvpr22}
Zhaohua Zheng, Jianfang Li, Lingjie Zhu, Honghua Li, Frank Petzold, and Ping
  Tan.
\newblock {GAT-CADNet}: Graph attention network for panoptic symbol spotting in
  {CAD} drawings.
\newblock In \emph{CVPR}, 2022.

\bibitem[Zhou et~al.(2019)Zhou, Qi, and Ma]{zhou_lcnn_iccv19}
Yichao Zhou, Haozhi Qi, and Yi Ma.
\newblock End-to-end wireframe parsing.
\newblock In \emph{ICCV}, pages 962--971, 2019.

\bibitem[Zhu et~al.(2021)Zhu, Su, Lu, Li, Wang, and
  Dai]{zhu_deformabledetr_iclr21}
Xizhou Zhu, Weijie Su, Lewei Lu, Bin Li, Xiaogang Wang, and Jifeng Dai.
\newblock Deformable {DETR}: Deformable transformers for end-to-end object
  detection.
\newblock In \emph{ICLR}, 2021.

\end{thebibliography}

}
\end{document}